\documentclass[letterpaper]{article} %
\usepackage[preprint]{aaai2027}  %
\usepackage[hyphens]{url}  %
\usepackage{graphicx} %
\usepackage{natbib}  %
\usepackage{caption} %
\usepackage{amsmath,amssymb}
\usepackage{booktabs}
\usepackage{xcolor}
\usepackage[table]{xcolor}
\usepackage{tikz}
\usepackage{pgfplots}
\pgfplotsset{compat=1.17}
\usepackage{placeins}
\definecolor{LightBlue}{RGB}{225,240,255}

\newcommand{\R}{\mathbb{R}}
\newcommand{\E}{\mathbb{E}}
\newcommand{\FVU}{\mathrm{FVU}}

\newcommand{\nleaf}{n_{\text{leaf}}}

\title{HaarSAE: A Concept Is a Neighbourhood, Not an Atom}
\author{
    Andrzej Bedychaj\textsuperscript{\rm 1},
    Adam Wróbel\textsuperscript{\rm 1},
    Łukasz Struski\textsuperscript{\rm 1},\\
    Marek Śmieja\textsuperscript{\rm 1},
    Marcin Kurdziel\textsuperscript{\rm 2},
    Jacek Tabor\textsuperscript{\rm 1,\rm 3}
}
\affiliations{
    \textsuperscript{\rm 1}Faculty of Mathematics and Computer Science, Jagiellonian University, Kraków, Poland\\
    \textsuperscript{\rm 2}AGH University, Kraków, Poland\\
    \textsuperscript{\rm 3}Centre for Credible Artificial Intelligence, Warsaw University of Technology, Poland
}

\begin{document}
\maketitle

\begin{abstract}
Sparse autoencoders (SAEs) report which dictionary atoms are active as a flat
list of indices. Visual concepts, however, are often carried by neighbourhoods
of correlated atoms, so two images of the same concept can activate disjoint
index sets. We show that the dictionary of a flat top-$k$ SAE can be organised
\emph{during training} into a fixed binary tree with semantic locality, at
negligible reconstruction cost and without altering the forward pass, decoder,
sparsity rule, or inference code. HaarSAE identifies atoms with the leaves of
the tree and adds a single Haar-wavelet proximity loss between the post-ReLU
activation profiles of sibling atoms. The weight of this loss is
\emph{reverse-annealed}, strong early in training and exactly zero at the end.
The final objective is therefore plain reconstruction, so any surviving
structure is a property of the learned dictionary rather than a test-time
constraint. On ImageNet ViT features, HaarSAE matches the flat baseline
($\Delta\FVU\!\approx\!0.001$) while grouping atoms into compact tree regions
whose nearby atoms are semantically related. Downstream, co-active atoms within
a subtree jointly carry class evidence. Subtree-aggregated features retain
almost all class information, ablating one active subtree damages
classification more than ablating the same number of random atoms, and two
images of a class agree on subtrees far more than on individual leaves. A
multi-seed control shows that what the training adds over merely reordering a
flat SAE into correlation clusters is the semantic alignment of these
neighbourhoods, which we propose as a natural unit for interpretation and
probing.
\end{abstract}

\section{Introduction}

\begin{figure*}[t]
\centering
\includegraphics[width=\textwidth]{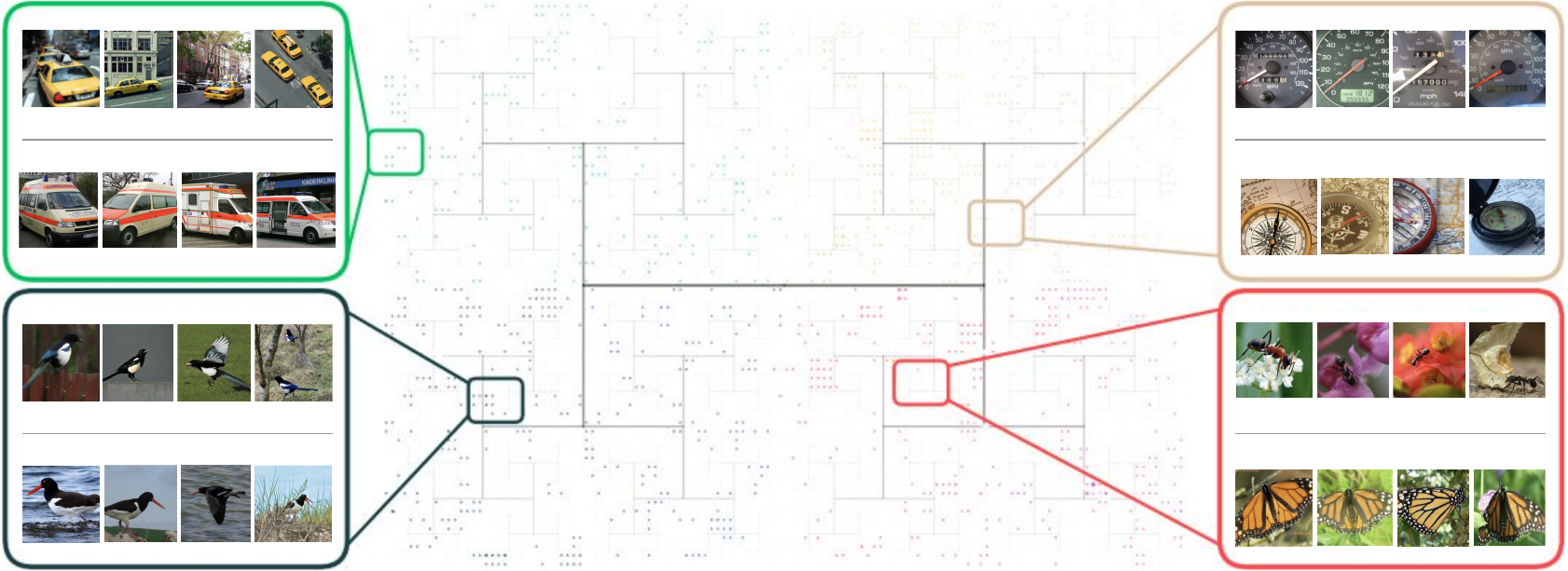}
\caption{\textbf{HaarSAE sorts a flat SAE's atoms into compact tree
neighbourhoods, with no class supervision.} The $\nleaf{=}8192$ dictionary
is drawn as a depth-$13$ H-tree; each leaf is one atom of a top-$32$
SAE on frozen ViT-S/16 \texttt{[CLS]} features. Four randomly chosen
depth-$10$ subtrees are magnified (side panels), each showing its $8$
leaves at their H-tree positions with the single most-activating
validation image per leaf. Although the only structural pressure is a Haar proximity loss on
sibling activations, annealed to zero by the end of training and using
no class labels, every random subtree returns images of one coherent
concept (cars, birds, dials, insects).}
\label{fig:teaser}
\end{figure*}

Sparse autoencoders recover an overcomplete dictionary of directions
from the activations of a frozen network, and have become a practical
route to monosemantic, human-interpretable features
\citep{cunningham2023sparse}. The dominant
modern variant is the top-$k$ SAE
\citep{gao2024scaling,makhzani2013ksparse} which encodes a dense activation vector using $k$ most strongly activated directions from a learned dictionary. This
recipe is strong empirically, but the dictionary it learns is oversimplified in an important way:
 every atom (a single learned dictionary feature) lives at the same scale, with no built-in
notion that one feature may be a specialisation or coarsening of
another. In other words, it is flat.

A common aspiration of SAE training is that a sufficiently large
dictionary will contain a dedicated monosemantic atom for each concept
\citep{cunningham2023sparse,gao2024scaling}. In practice, the
object we want to interpret is often not an atom but a neighbourhood
(Fig.~\ref{fig:teaser}).
As dictionaries grow, features split into clusters of related atoms
\citep{bussmann2024matryoshka}; broad atoms
are absorbed by narrower atoms that explain sub-cases
\citep{chanin2024absorption}; SAE latents are not canonical units of analysis
\citep{leask2025canonical}; and categorical concepts occupy
geometric regions of activation space rather than isolated directions
\citep{park2024hierarchical,park2024linear}. Consequently, different inputs from the same semantic
class can be represented by nearby but formally different atoms.

\medskip
\noindent\emph{A concept is not an atom; it is a neighbourhood of
atoms.} The flat top-$k$ SAE has no direct way to represent such structure. It
returns merely a list of $k$ atom indices, so two images of the same class can
look unrelated when their active leaves are disjoint, even if those
leaves lie in the same small region of dictionary space. We confirm
this empirically downstream (Sec.~\ref{ssec:downstream}): in our trained
model the top-$32$ active leaves of two same-class validation images agree far
more on their tree neighbourhoods than on individual leaves. Moreover,
ablating a single active subtree is markedly more damaging to
classification than ablating the same atom budget at random. Co-active atoms in a neighbourhood thus jointly carry class evidence, which
makes the neighbourhood a natural unit of interpretation.

If concepts live in neighbourhoods, interpretability needs a topology
on the dictionary. The analyst should be able to recognise that
$\{i_1,\dots,i_k\}$ on one input and $\{j_1,\dots,j_k\}$ on another are
two samples from the same concept region, not unrelated collections of
indices. The desired report is therefore a tree address with a chosen
granularity -- ``this subtree'', not merely ``these leaf indices''.
Qualitatively (Supplementary Material), the
top-$32$ leaves activated by $1000$ images of the same ImageNet class
do not scatter uniformly through the dictionary; they form compact
class-specific regions of a fixed tree, even though no class labels or
tree-aware decoder were used in SAE training.

What is missing is a method that adds neighbourhood structure while
leaving the SAE itself alone. HaarSAE does exactly this. \emph{The
architecture is exactly that of the flat top-$k$ SAE of
\citet{gao2024scaling}}, with
$\nleaf=2^{d}$ atoms identified with the leaves of a complete binary tree.
Structure enters through one added loss term: a
Haar-wavelet regulariser on per-leaf post-ReLU activation profiles, under
a reverse-annealed weight $\lambda{:}4\!\to\!0$. Because $\lambda$ vanishes by the end of training, the final objective is the plain
reconstruction loss. Any surviving tree structure is therefore a property of the
learned dictionary, not of a test-time constraint. The learned tree costs almost no reconstruction at the endpoint. The
neighbourhood view has precedents \citep{bhalla2026manifolds,hsae_2026}; our
contribution is a specific mechanism, a fixed-tree regulariser used only
during training. We compare to related approaches in Sec.~\ref{sec:related} and detail our method in
Sec.~\ref{sec:model}.

\paragraph{Contributions\footnote{Code is available at \url{https://github.com/gmum/HaarSAE}.}.}
\begin{itemize}
\item \textbf{A concept is a neighbourhood, not an atom.} We show that in a
trained SAE co-active atoms within a \emph{subtree} jointly carry class
evidence: subtree ablation, a compact depth-$8$ probe,
and same-class agreement all favour the neighbourhood over the individual
leaf (Sec.~\ref{ssec:downstream}).
\item \textbf{HaarSAE -- a regulariser-only tree overlay.} We organise a flat
top-$k$ SAE's dictionary into a fixed binary tree \emph{during training}, without
touching its architecture, decoder, top-$k$ rule, or inference code
(Sec.~\ref{sec:model}). Structure comes from a single reverse-annealed
Haar proximity loss on sibling activation profiles
(Sec.~\ref{ssec:revann}), and the same recursion yields a zero-parameter,
multi-scale readout at every internal node (Sec.~\ref{ssec:pernode}).
\item \textbf{Negligible reconstruction cost, semantic locality.} At the
reverse-anneal endpoint HaarSAE recovers the flat baseline's reconstruction
($\Delta\FVU\!\approx\!0.001$), and the structure emerges across six
backbones (Sec.~\ref{ssec:backbones}). A multi-seed decisive control then
isolates the training-specific gain as the \emph{semantic} alignment of the
neighbourhoods, since ablation selectivity and coarse stability are
recoverable by merely reordering a flat SAE (Sec.~\ref{sec:ablations}).
\end{itemize}

\section{Related work}
\label{sec:related}

Two threads of prior work bear on HaarSAE. We first review how existing
sparse autoencoders introduce hierarchy, then the concept-geometry,
tree-structured sparse coding, and annealing ideas that HaarSAE builds on.

\paragraph{Sparse autoencoders and hierarchy.}
SAEs recover interpretable dictionaries from frozen activations under
various sparsity rules: $L_{1}$
\citep{cunningham2023sparse}, top-$k$
\citep{gao2024scaling,makhzani2013ksparse}, gated
\citep{rajamanoharan2024gated}, JumpReLU \citep{rajamanoharan2024jumprelu}
and batch-top-$k$ \citep{bussmann2024batchtopk}. As dictionaries grow,
atoms split into near-duplicate clusters
\citep{bussmann2024matryoshka} and broad atoms
are absorbed by narrower ones \citep{chanin2024absorption} -- artefacts of
the flat-atom scheme that motivate adding hierarchy. Existing hierarchical
SAEs make hierarchy \emph{architectural}: Matryoshka nests reconstructing
prefixes \citep{bussmann2024matryoshka}; a concurrent Tree SAE learns a
$2$-$4$-level topology with per-layer decoders and mask-gated children
\citep{tree_sae_lm_2026}; hSAE imposes parent-child JumpReLU constraints
\citep{hsae_2026}; MP-SAE unrolls matching pursuit to capture hierarchical
features \citep{costa2025flat}; and a hierarchical CLIP SAE stacks expansion levels
\citep{msae_clip_2025}. HaarSAE instead leaves the forward pass identical
to \citet{gao2024scaling} and puts hierarchy in the training signal alone,
recovering the flat baseline at the reverse-anneal endpoint. Tree SAE and hSAE
target language models. The one vision-domain
hierarchical baseline is the Matryoshka CLIP SAE \citep{msae_clip_2025},
which we therefore compare against empirically across six backbones
(Sec.~\ref{ssec:backbones}).

\paragraph{Concept geometry, tree coding, and annealing.}
Concepts occupy geometric \emph{regions}, not isolated directions
\citep{park2024hierarchical,park2024linear}. Moreover, individual SAE
atoms are seed-unstable, while the geometry they span is reproducible
\citep{gerasimov2026seed}. Consequently, the reliable unit of interpretation is the neighbourhood, as
we argue. Classical tree-group sparse coding
\citep{jenatton2011hierarchical} used hierarchical penalties on a
dictionary. HaarSAE is a modern, regulariser-only instantiation on
transformer activations with a reverse-annealed weight. Reverse annealing, i.e.,
enforcing a strong prior first and relaxing it as training progresses, mirrors deflation and
sparse-Bayesian strategies from compressed sensing, here repurposed to
inject dictionary hierarchy. Finally, our semantic evaluation lives in
CLIP text-embedding space, which is strongly anisotropic; we therefore
mean-center the class embeddings before any cosine, the mean-removal step
of the standard \emph{all-but-the-top} postprocessing
\citep{mu2018allbutthetop}.

\section{HaarSAE Algorithm}
\label{sec:model}

This section builds HaarSAE in four steps. We first recall the flat
top-$k$ SAE that our method leaves untouched (Sec.~\ref{ssec:flat-sae}),
then add the tree indexing and Haar regulariser (Sec.~\ref{ssec:haar}),
the zero-parameter per-node readout they enable (Sec.~\ref{ssec:pernode}),
and the reverse-anneal schedule that keeps its reconstruction cost negligible
(Sec.~\ref{ssec:revann}).

The idea is simple. We keep the SAE exactly as it is and, during training
only, ask atoms that sit next to each other in a fixed binary tree to fire
on the same inputs. If neighbouring atoms co-activate, a concept spread
across several atoms lands in one contiguous subtree, so the analyst can
name a region of the dictionary instead of a bag of indices. We apply this
pressure hardest at the start and remove it entirely by the end, so the
deployed model is an ordinary top-$k$ SAE that happens to carry a tree.

\begin{figure}[t]
\centering
\includegraphics[width=\columnwidth]{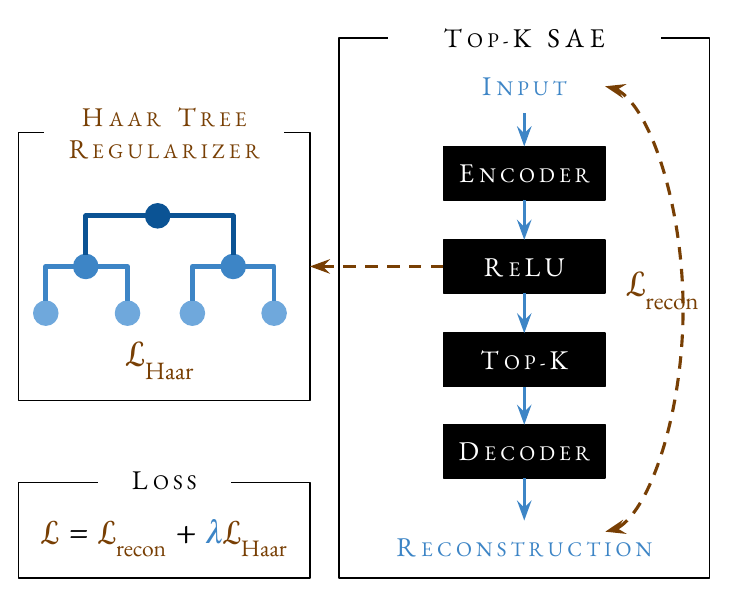}
\caption{\textbf{Model comparison.} \textbf{Right:} a standard top-$k$ SAE
(encoder, ReLU, top-$k$ mask, decoder) trained on reconstruction
$\mathcal{L}_{\text{recon}}$. \textbf{Left:} HaarSAE keeps that exact
forward pass, decoder, and sparsity rule, adding only the Haar tree
regulariser $\mathcal{L}_{\text{Haar}}$ (orange) on sibling post-ReLU
profiles, under the reverse anneal $\lambda\!\to\!0$; the inference-time
model is unchanged (Sec.~\ref{sec:model}).}
\label{fig:model_comparison}
\end{figure}

\subsection{Standard Top-$k$ SAE}
\label{ssec:flat-sae}

Let $v\in\R^{D}$ be a frozen activation to be explained. The model is the
standard top-$k$ SAE of \citet{gao2024scaling}, with a dictionary size of $\nleaf = 2^{d}$, where $d \in \mathbb{N}_+$ is the depth of the learned tree (Sec.~\ref{ssec:haar}). Write
$b_{\text{pre}}\!\in\!\R^{D}$ for a learnable pre-bias, put
$\bar v = v - b_{\text{pre}}$, and parameterise the encoder with
$(W_{\text{enc}},\,b_{\text{enc}})\in\R^{\nleaf\times D}\!\times\!\R^{\nleaf}$
and the decoder with $W_{\text{dec}}\!\in\!\R^{D\times\nleaf}$. The forward pass then becomes:
\begin{equation}
  w = W_{\text{enc}}\,\bar v + b_{\text{enc}},\
  t = \mathrm{ReLU}(w),\
  \tilde z = \mathrm{TopK}_{k}(t),
  \label{eq:flat-fwd}
\end{equation}
\begin{equation}
  \hat v = W_{\text{dec}}\,\tilde z + b_{\text{pre}}.
  \label{eq:flat-rec}
\end{equation}
Decoder columns are renormalised to unit norm after every step
(equivalent column normalisation as in \citet{gao2024scaling}). Absent tree learning, the
training loss is the standard reconstruction mean-squared error:
\begin{equation}
  \mathcal{L}_{\text{recon}} \;=\; \E\,\|v - \hat v\|^{2}.
  \label{eq:flat-loss}
\end{equation}
Note that under this formulation atom indices are arbitrary and carry no semantic content.

\subsection{Tree indexing and the Haar regulariser}
\label{ssec:haar}

We want sibling atoms to behave alike and distant atoms to differ, at every
scale. The Haar-wavelet energy measures exactly that, so minimising it
pushes the dictionary toward a tree in which nearby leaves respond alike.
Depth sets the granularity at which activations are pooled, not an order of
generality: we claim semantic locality, not parent-child generalisation.

In HaarSAE, we \emph{interpret} atoms $\{0,\dots,\nleaf-1\}$ as leaves of a
complete binary tree of depth $d$, with nodes $2v$ and $2v{+}1$ at
level $d$ being the children of node $v$ at level $d{-}1$. The
internal nodes of the tree are referred to by their level $h$
($h\!=\!0$ at the root, $h\!=\!d$ at the leaves) and position
$v\in\{0,\dots,2^{h}-1\}$ within the level. Importantly, the tree exists only as an
indexing convention; the forward pass \eqref{eq:flat-fwd}-\eqref{eq:flat-rec}
does not depend on it.

To turn this indexing into a structural prior, we regularise the
\emph{empirical activation profiles} of the leaves and their ancestors. Concretely, for a minibatch
$\{v_b\}_{b=1}^{B}$, let
\[
  t_b = \mathrm{ReLU}(W_{\text{enc}}(v_b-b_{\text{pre}})
        + b_{\text{enc}})\in\R^{\nleaf}
\]
be the pre-top-$k$ activation vector of the SAE encoder. We
attach to each leaf $i$ its activation profile over the input batch:
\begin{equation}
  \phi^{(d)}_{i}
  \;=\;
  \bigl(t_1[i],\dots,t_B[i]\bigr)
  \;\in\;\R^{B}.
  \label{eq:leaf-profile}
\end{equation}
We then propagate profiles upward by pair-averaging,
\begin{equation}
  \phi^{(h-1)}_{v}
  \;=\;
  \tfrac{1}{2}\bigl(\phi^{(h)}_{2v}+\phi^{(h)}_{2v+1}\bigr),
  \quad h=d,\,d-1,\,\dots,\,1,
  \label{eq:mean-pool}
\end{equation}
and define the \emph{Haar-wavelet energy} as the sum of squared sibling-profile differences over all dyadic levels of the tree:
\begin{equation}
  \mathcal{L}_{\text{Haar}} \;=\;
  \frac{1}{(\nleaf - 1)B}
  \sum_{h=1}^{d}\sum_{v=0}^{2^{h-1}-1}
  \bigl\|\phi^{(h)}_{2v} - \phi^{(h)}_{2v+1}\bigr\|^{2}.
  \label{eq:haar}
\end{equation}
This is a Haar-type multi-resolution energy of the leaf activation
profiles $(\phi^{(d)}_{0},\dots,\phi^{(d)}_{\nleaf-1})$, with each
$\phi^{(d)}_{i}\in\R^{B}$ treated as a data-dependent sample
\citep{mallat2009wavelet}. The factor \mbox{$(\nleaf-1)B$} averages over all
sibling comparisons and minibatch examples. The full training loss is
\begin{equation}
  \mathcal{L} \;=\; \mathcal{L}_{\text{recon}}
                  + \lambda\,\mathcal{L}_{\text{Haar}},
  \label{eq:total-loss}
\end{equation}
with $\lambda\!\geq\!0$ a single dimensionless hyperparameter. The tree regulariser therefore acts on an atom's empirical
pre-top-$k$ response pattern, not directly on the static encoder
weights.

Both the recursion \eqref{eq:mean-pool} and the squared-difference sum
\eqref{eq:haar} are computed directly from the minibatch activation
matrix already produced by the encoder. The additional work is
$O(B\nleaf)$ additions and subtractions, with no extra parameters. In
our setting, this is small compared with the General Matrix Multiply encoder cost
$O(B\nleaf D)$ (GEMM). Furthermore, our method has no per-level decoder and no per-level top-$k$. We also do not use any auxiliary reconstruction objective.

\subsection{Why per-node representations work?}
\label{ssec:pernode}

The recursion \eqref{eq:mean-pool} provides a multi-scale readout
of the tree: by induction, the level-$h$ profile at internal node $v$
is the mean of the post-ReLU leaf profiles in $v$'s subtree,
\begin{equation}
  \phi^{(h)}_{v} \;=\;
  \frac{1}{2^{d-h}}
  \sum_{l\in\text{subtree}(v)} \phi^{(d)}_{l}.
  \label{eq:internal-profile}
\end{equation}
This is the empirical activation-profile representation of node $v$
used in the correlation and semantic evaluations of
Sec.~\ref{sec:experiments}. Note that this representation introduces no new training parameters over the classical top-$k$ SAE.

Three properties of \eqref{eq:haar} explain why this delivers
hierarchy without changing the SAE architecture. First, it penalises
sibling-profile differences at \emph{every} dyadic level (the
standard multi-scale decomposition \citep{daubechies1992ten}). Second, it
is \emph{behavioural}, i.e. acts on post-ReLU profiles, leaving decoder
geometry free. And third, it uses only the activation matrix, so it
composes with any decoder parameterisation.

\subsection{Why a reverse-annealed schedule?}
\label{ssec:revann}

HaarSAE schedules the Haar proximity loss \eqref{eq:haar} under a
\emph{reverse-annealed} weight $\lambda$. Concretely,
\emph{$\lambda$ is decreased linearly from $\lambda_{0}$
down to $\lambda_{T}=0$ over the entire training run.} The key
property of this schedule is not the choice of $\lambda_{0}$,
but the choice of $\lambda_{T}$: at the end of training the proximity
weight is \emph{exactly zero}, so the loss \eqref{eq:total-loss}
reduces to the plain reconstruction objective \eqref{eq:flat-loss} of a
standard top-$k$ SAE \citep{gao2024scaling}, with no auxiliary
term whatsoever. The hierarchy is paid for entirely during the
early high-$\lambda$ phase and is then permitted -- explicitly -- to
remain whatever survives free reconstruction at the end.

Formally, the schedule is
\[
  \lambda_t \;=\; \lambda_0 + \frac{t}{T-1}\,(\lambda_T - \lambda_0),
  \qquad t=0,1,\dots,T-1,
\]
with $\lambda_0 = 4$ and $\lambda_T = 0$ throughout the paper. At
the start, $\lambda$ is large and the Haar proximity dominates the
training signal; at the finish, $\lambda=0$ and \emph{only} the
reconstruction objective remains.

\paragraph{Reverse-annealing is a material aspect of the method, not a tuning detail.}
The proximity loss \eqref{eq:haar} aligns sibling profiles, while
reconstruction loss \eqref{eq:flat-loss} pushes atoms apart to cover the
input geometry. The two pressures oppose, and reverse annealing exploits
their \emph{order}. With $\lambda$ large at the start of training, sibling
co-activation forms first, anchoring the tree while the encoder is near
random init. As $\lambda\!\to\!0$, the optimiser sharpens reconstruction
\emph{within} the fixed topology. This is why the structure costs so little
reconstruction (Sec.~\ref{ssec:fvu}). Because the run \emph{visits} every
$\lambda\!\in\![0,\lambda_0]$, its checkpoints trace the
reconstruction/structure trade-off at no extra cost
(Sec.~\ref{ssec:lambda-sweep}). In the Supplementary Material we report forward-anneal ablation, which directly confirms that
the direction of the cost schedule matters.

\section{Experiments}
\label{sec:experiments}

We evaluate HaarSAE from training-time structure through to downstream use.
After reconstruction cost (Sec.~\ref{ssec:fvu}) we quantify the tree's
sibling correlation and semantic alignment
(Secs.~\ref{ssec:corr}--\ref{ssec:semantic-eval}) and trace their trade-off
along the anneal (Sec.~\ref{ssec:lambda-sweep}); we then test whether
concepts live in subtrees (Sec.~\ref{ssec:downstream}), whether the effect
generalises across six backbones (Sec.~\ref{ssec:backbones}), and isolate
what the training uniquely adds with a decisive control
(Sec.~\ref{sec:ablations}).

The comparison is deliberately narrow: we hold the forward pass, decoder,
sparsity budget, and atom count fixed and ask whether the Haar signal
creates useful topology without damaging reconstruction, taking the
matched-size flat top-$k$ SAE as the natural baseline. Unless noted, all
results use the frozen ViT-S/16 \texttt{[CLS]} token over ImageNet-1k at
$\nleaf{=}8192$, $k{=}32$; the full training setup and cost are in the
Supplementary Material.

\subsection{Leaf-level reconstruction}
\label{ssec:fvu}
We first ask the price of the tree: does the Haar signal cost any
reconstruction fidelity once it is annealed away? We report the
fraction-of-variance unexplained at the leaf level,
$\FVU = \E\|v-\hat v\|^{2}/\E\|v - \E[v]\|^{2}$ (the population ratio of
summed residual to summed centered variance), on the $50{,}000$-image
held-out validation embeddings (Tab.~\ref{tab:fvu}).%
\footnote{We use this population convention everywhere except
Sec.~\ref{ssec:backbones}, which applies the per-sample variance ratio of
\citet{msae_clip_2025} to all methods (flat ViT-S/16: $0.191$ per-sample vs.\
$0.208$ population). The two can differ by up to ${\approx}2\times$ on
contrastive CLIP features.}

\begin{table}[t]
\centering
\small
\begin{tabular}{lc}
\toprule
\textbf{Model} & \textbf{FVU $\downarrow$} \\
\midrule
Flat top-$32$ SAE \citep{gao2024scaling} & $0.208$ \\
HaarSAE, fixed $\lambda=3$ & $0.224$ \\
\rowcolor{LightBlue}
\textbf{HaarSAE, reverse-anneal $\lambda{:}4\!\to\!0$ (ours)} & $\mathbf{0.209}$ \\
\bottomrule
\end{tabular}
\caption{Leaf-level reconstruction (fraction of variance unexplained,
$\FVU$) on ImageNet ViT-S/16 \texttt{[CLS]}; $\nleaf{=}8192$, $k{=}32$.}
\label{tab:fvu}
\end{table}

\emph{Reverse-annealed HaarSAE matches the flat top-$32$ SAE baseline
to within $\Delta\FVU\!=\!0.001$ at $0.97\%$ wall-clock overhead}. The reverse-anneal
endpoint FVU is $0.209\pm0.0001$ over $3$ seeds, so the near-parity with
the flat baseline is not a single-seed fluke.
The structural regulariser imposes a small, consistent reconstruction
cost, negligible in practice, once it is annealed to zero at the end of
training. A fixed-$\lambda$ schedule at $\lambda=3$
pays $+0.016$ leaf $\FVU$ for stronger sibling structure
(Sec.~\ref{ssec:corr}). The reverse anneal recovers baseline-level FVU
while preserving a substantial fraction of that structure
(Sec.~\ref{ssec:lambda-sweep}). FVU hides one cost: $12$--$14\%$ of HaarSAE's
atoms never enter the top-$32$ on held-out data.

Although the model is trained and reconstructed only at the leaf level,
the Haar recursion \eqref{eq:internal-profile} gives a meaningful
profile $\phi^{(h)}_{v}$ at every internal node. These profiles are not
an auxiliary decoder path; they are a zero-parameter multi-scale readout
of how each subtree responds on the data. We use them below for LCA-binned
correlation and CLIP-semantic tests.

\subsection{Sibling correlation by lowest common ancestor depth}
\label{ssec:corr}

\begin{figure}[t]
\centering
\includegraphics[width=\columnwidth]{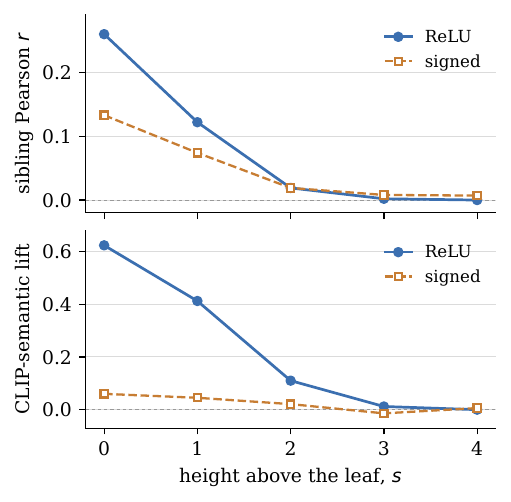}
\caption{\textbf{Sibling structure vs.\ tree scale.} \textbf{Top:} sibling
activation correlation (Sec.~\ref{ssec:corr}); \textbf{bottom:} CLIP-semantic
lift (Sec.~\ref{ssec:semantic-eval}); both vs.\ height $s$ above the leaf
($s{=}0$ = sibling leaves), for the ReLU (main model) and signed
(ablation) variants; the \emph{signed} ablation uses the pre-ReLU
activations $w$ instead of $t{=}\mathrm{ReLU}(w)$. Correlation is
binned by pair LCA depth and re-indexed as $s=(d{-}1)-\text{LCA}$ so sibling
leaves sit at $s{=}0$.}
\label{fig:structure}
\end{figure}

We measure the Pearson correlation between every
pair of leaf activations over the validation set, and bin those correlations
by the depth of the pair's lowest common ancestor (LCA) in the tree (Fig.~\ref{fig:structure}, top).
Sibling pairs share an LCA at depth $d-1$ (one step above the leaves), while
distant pairs that share only the root have LCA depth $0$. We compute
this on both the signed leaf pre-activations $w$ and the post-ReLU
activations $t = \mathrm{ReLU}(w)$.

The post-ReLU sibling Pearson of $+0.260$ ($+0.260\pm0.002$ over
$3$ seeds) is the \emph{remainder}
of the structure anchored under early high-$\lambda$ pressure and
surviving full decay to $\lambda=0$. The $\lambda\!\equiv\!0$
control yields sibling Pearson within noise of zero on both metrics
(Sec.~\ref{ssec:lambda-sweep}). The $+0.260$ is therefore a property
of the schedule, not the architecture. The profile is sharp at
siblings, decays cleanly through two levels, and reaches background
($\!\sim\!10^{-3}$) by depth $\leq 8$. Fixed $\lambda=3$ buys
roughly $2\times$ stronger sibling correlation for $+0.016$ leaf
$\FVU$. Intermediate reverse-anneal snapshots interpolate between
the two regimes.

\subsection{Semantic alignment of the sibling structure}
\label{ssec:semantic-eval}

The previous subsection shows sibling atoms are correlated in
\emph{activation}; we now ask whether they are related in \emph{meaning}.
To judge meaning without new labels we need a semantic coordinate for each
atom, and we borrow the standard tool: the text-embedding space of CLIP
\citep{radford2021clip}. SAE dictionary directions have been shown to align
with the CLIP text embeddings of the concepts they encode, so those
embeddings can name features without supervision
\citep{rao2024discover,oikarinen2023clipdissect}; we use the same space to
\emph{compare} atoms rather than to name them.

Concretely, for each atom $a$ at height $s$ above the leaves ($s{=}d-h$) let
$\mu^{(s)}_{a}[c]$ be its mean post-ReLU activation on validation images of
class $c$, and $\mathrm{top}_{N}(a)$ ($N{=}20$) the classes that maximise
it. Writing $e_{c}\in\R^{512}$ for the mean-centered%
\footnote{We subtract the mean text embedding
$\bar e = \frac1{1000}\sum_{c} e_{c}$ over the $1000$ prompts before any
cosine (the all-but-the-top mean-removal step, Sec.~\ref{sec:related}). The
lift magnitude is thus normalisation-dependent, but every arm and baseline
uses the identical transform, so the \emph{relative} comparisons (sibling
vs.\ random, and the controls of Sec.~\ref{sec:ablations}) are unaffected by
the choice.}
CLIP text embedding of ``\texttt{a photo of a \{class\_name\}}'', we
summarise atom $a$ by its \emph{semantic centroid}, the activation-weighted
mean of its top classes' embeddings:
\begin{equation}
  \bar e_{a}^{\,\text{ReLU}}
  = \frac{\sum_{c\in\mathrm{top}_{N}(a)} \mu^{(s)}_{a}[c]\,e_{c}}
         {\sum_{c\in\mathrm{top}_{N}(a)} \mu^{(s)}_{a}[c]}.
  \label{eq:centroid-relu}
\end{equation}
The centroid places each atom at the semantic centre of mass of the classes
it fires on, so two atoms that respond to the same kind of image sit close
in CLIP space. We report the \emph{lift}: the sibling-pair centroid cosine
$\cos(\bar e_{a},\bar e_{b})$ in excess of a random-pair baseline at the
same tree level (Fig.~\ref{fig:structure}, bottom); a lift of $0$ means siblings are no
more semantically related than two atoms drawn at random. A signed variant
builds the centroid from the raw pre-ReLU profile (top-$N$ by absolute
value, $L_{1}$-normalised weights) so atoms can both attract toward
preferred classes and repel from avoided ones.

Sibling atoms are $+0.623$ cosine closer in CLIP space than random
pairs at the leaves ($+0.623\pm0.007$ over
$3$ seeds). The lift survives at the first internal level
($+0.412$ at $s{=}1$) and decays as subtrees broaden. The
signed-centroid variant has small lift, consistent with discriminative
information living mainly in the ReLU-positive profile. The
$\lambda\!\equiv\!0$ control has statistically zero lift.
The $+0.63$ lift is a residual semantic structure
created by Haar pressure and surviving full decay to $\lambda{=}0$. A
fixed-$\lambda{=}3$ run retains a larger lift ($+0.757$ at $s{=}0$), but
pays in reconstruction (Sec.~\ref{ssec:lambda-sweep}). The structure is
therefore \emph{local}: strong between siblings, it fades within a few levels.

The Supplementary Material gives the visual counterpart: each class
occupies a compact, class-specific region of the fixed H-tree (golden
retriever and street sign light up disjoint compact regions). Note that
H-tree layout and SAE training use no class
labels. The separation is therefore a consequence of the Haar regulariser
grouping co-responsive atoms into adjacent subtrees.

\subsection{Lambda sweep}
\label{ssec:lambda-sweep}

Checkpointing every $40$ epochs and evaluating FVU, sibling Pearson,
and CLIP lift gives us a complete $\lambda$ sweep in a single run. Here we outline main findings from this sweep. Additional discussion is in the Supplementary Material.

The last-epoch endpoint recovers the flat top-$32$
baseline FVU ($0.209$ vs.\ $0.208$) while retaining a strong residual
structural signature (sibling ReLU $+0.260$, CLIP $s{=}0$
$+0.623$ -- both two orders of magnitude above the flat baseline noise
floor). The intermediate epoch~280 snapshot ($\lambda{\approx}2.6$) matches
the fixed-$\lambda{=}3$ control's structure at lower reconstruction cost
(FVU $0.223$ vs.\ $0.224$, sibling ReLU $+0.493$ for both). A user
can stop the reverse anneal at any epoch to pick a point on this
trade-off curve without launching a fresh fixed-$\lambda$ run.

\paragraph{Schedule-direction ablation.}
Running the same linear ramp in the opposite direction
(regularization weight linearly increasing from $0\!\to\!4$) reaches comparable
sibling correlation but pays higher FVU ($0.229$ vs.\ $0.209$) and
collapses the CLIP-semantic lift up the tree ($s{=}1$: $+0.135$ vs.\ ours
$+0.412$). Schedule direction therefore
matters more than schedule shape, and sibling correlation alone does not
capture the useful structure. See Supplementary Material for more details.

\paragraph{Starting point $\lambda_{0}$ is at the knee.}
Training a fresh run per start (flat $\lambda{\equiv}0$; fixed
$\lambda\!\in\!\{1,3\}$; reverse $\lambda_{0}\!\in\!\{1,2,4,8,16\}$),
retained structure rises monotonically with $\lambda_{0}$ but so does
endpoint FVU. $\lambda_{0}{=}4$ ($\FVU{=}0.209$) is the \emph{largest}
start still within $0.001$ of the flat baseline ($0.208$) - the
negligible-cost threshold. $\lambda_{0}{=}8,16$ retain more
structure but leave that band ($\FVU{=}0.210,0.212$). So $\lambda_{0}{=}4$
is the knee of the frontier, not an arbitrary choice.

\subsection{Testing the neighbourhood, not the atom}
\label{ssec:downstream}

The training-time metrics of
Sec.~\ref{ssec:fvu}-~\ref{ssec:semantic-eval} show that HaarSAE
learns a tree organisation \emph{compatible} with the data. We now ask
three downstream questions that test the central claim of the paper, namely,
that \emph{concepts live in subtrees, not in individual atoms}. We use
exactly the same headline reverse-anneal checkpoint plus a frozen
linear $1000$-way classifier on the ViT-S \texttt{[CLS]} token that
the SAE was trained to reconstruct. None of the three uses any new
training of the SAE itself.

\paragraph{Ablation: do co-active subtrees carry class evidence?}
For each of $N{=}50{,}000$ validation images we compute the SAE's top-$32$
active leaves, find the level-$h$ subtree containing the largest number
of them (called the ``dominant subtree''), and ablate \emph{all} active leaves
in that subtree. As a control we ablate the same number of active
leaves selected uniformly at random from the rest of the top-$32$
set. This matches the ablation budget exactly. We then decode through
the SAE and pass the reconstruction through the frozen
ViT-S$\to$ImageNet classifier. The drop in classification accuracy
measures how much information the ablated set carried.

\begin{figure}[t]
\centering
\includegraphics[width=\columnwidth]{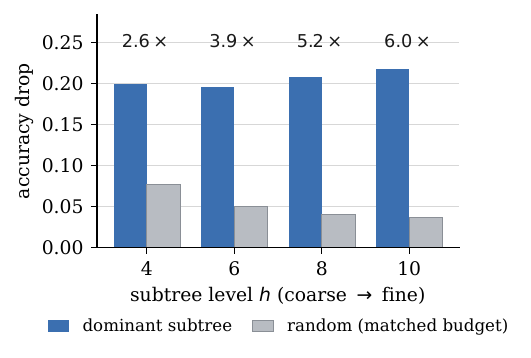}
\caption{\textbf{Subtree ablation (ViT-S/16).} Accuracy drop from
ablating the dominant level-$h$ subtree's active leaves (blue) vs.\ the same
number of random leaves from the ``rest of the top-$32$'' set (grey);
selectivity ratio (subtree\,/\,random, mean\,$\pm$\,std, $3$ seeds) annotated
above each level. Drops measured from the SAE reconstruction ($0.768$; raw
\texttt{[CLS]} $0.764$). Full per-level numbers in the Supplementary Material.}
\label{fig:causal}
\end{figure}

The selectivity ratio (Fig.~\ref{fig:causal}) exceeds one at every level
and grows with $h$: at $h{=}10$, ablating ${\sim}2.9$ atoms from one
$8$-leaf subtree is $6\times$ more damaging than the same budget drawn at
random. Co-active atoms in one subtree thus jointly carry class evidence; we do not
claim that a subtree is a causal concept. This is a
property of any \emph{coherent co-active cluster}, though, not of HaarSAE
specifically: a flat SAE reordered into correlation clusters post-hoc
reaches the same selectivity (and overtakes HaarSAE at the finest level -- see
Sec.~\ref{sec:ablations}). The decisive control shows the HaarSAE-specific
property is the \emph{semantic} alignment of these neighbourhoods, not
their ablation selectivity.

\paragraph{Compressibility: how many features per level?}
We train, separately, a $1000$-way linear probe on top of the
subtree-aggregated post-ReLU activations at each level $h$ (a probe at
level $h$ uses $2^{h}$ features, the leaf sums within each level-$h$
subtree). For reference we also train the same probe on the raw
$D{=}384$ ViT-S \texttt{[CLS]} embedding the SAE was trained to
reconstruct. Probes are AdamW, $12$ epochs, $400$k training images,
$50$k validation images; the full per-level table (with the Matryoshka and
clustered-flat-SAE comparison) is in the Supplementary Material.

The leaf-level probe matches raw \texttt{[CLS]} ($+2.0$\,pp), so the SAE
preserves the class-relevant information. At $h{=}8$, a $256$-feature
subtree probe reaches $0.732$: $4.8$\,pp below raw \texttt{[CLS]}
($0.780$) with one-third fewer features, and $6.8$\,pp below the leaf
probe ($0.800$) with $32\times$ fewer. This compression is not specific
to the tree: a random grouping of the same atoms into $256$ equal groups
reaches $0.733$ (five-seed mean). The tree helps only at coarser levels.
Over five seeds, it beats random grouping by $0.077\pm0.007$ at $16$
features and by $0.061\pm0.005$ at $64$ (paired differences, $95\%$ CI),
but accuracy is much lower there. At $256$ features it is slightly worse
than random grouping ($-0.002\pm0.001$), and at $1024$ it is worse by
$0.007$ (CI half-width below $0.001$). Coarse subtrees are thus more
informative than random groups of the same size, but finer ones are not.

\paragraph{Stability: do same-class images share leaves?}
For up to $300$ validation image pairs per class we project each active leaf to
its level-$h$ subtree and measure how often the top-$1$ leaves share a
subtree and how much the top-$32$ sets overlap. Same-class images share only $9\%$ of their
top-$32$ leaves but $70\%$ of their depth-$4$ subtrees: it is the
\emph{neighbourhood}, not the leaf list, that repeats across instances.
Raw coarse-Jaccard is partly a coarsening artefact (an arbitrary tree
already reaches ${\approx}0.79$ at $h{=}4$), so the structure-specific
quantity is the cross-class-normalised Jaccard-\emph{lift}. Under it
HaarSAE keeps a small but significant edge at the \emph{fine} levels
($h{=}13/11/9$), while the coarse advantage is not HaarSAE-specific
(Sec.~\ref{sec:ablations}). See Supplementary Material for full results.

\paragraph{Image-level: do leaves within a cluster fire on the same content?}
The magnified dog cluster is one intact depth-$10$ subtree (leaves
$2008{-}2015$): ranking validation images by per-leaf activation, all $72$
top-$9$ thumbnails are retriever-shaped dogs differing only in fur colour,
and the street-sign subtree (leaves $3324{-}3327$) returns text-bearing
signage on all four leaves. Full grids are in the Supplementary Material.

Together, the three tests give a consistent picture: 1) ablating one
subtree is up to $6\times$ more selective than ablating the same
number of random atoms, 2) coarse subtree features ($16$--$64$ groups) are more
class-informative than random groups of the same size, although this
advantage is gone at $256$ groups, and 3) the top-$32$ active sets agree only on
neighbourhoods, not on individual leaves. The constituent
leaves of a single magnified neighbourhood also return the same kind
of top-activating images, differing only in fine appearance
attributes. The headline narrative -- that the dictionary is most
usefully read as a tree of concept neighbourhoods rather than as
a list of atoms -- is supported in part by these tests, and not
just by the within-training-loss metrics of
Sec.~\ref{ssec:fvu}-~\ref{ssec:semantic-eval}.

\subsection{Reconstruction and structure across backbones}
\label{ssec:backbones}

To check that HaarSAE's reconstruction cost stays small relative to a plain top-$k$ SAE and to
place it against an external hierarchical-SAE baseline (the Matryoshka
CLIP SAE of \citet{msae_clip_2025}), we train all three methods at matched
dictionary size ($\nleaf{=}8192$, $k{=}32$, per-sample FVU for all
methods, one run each) on six frozen backbones: the supervised ViT-S/16, CLIP
ViT-B/16 and ViT-L/14, and ConvNeXt-S/B/L. The full FVU table and a
per-method CLIP-semantic-lift table are in the Supplementary Material. Two
facts hold on every backbone: HaarSAE's FVU is within $0.002$ of the flat SAE's,
while the flat SAE carries essentially \emph{zero} tree structure (sibling
ReLU $\approx{+}0.001$, CLIP lift $\approx 0$) and HaarSAE is strongly
positive (sibling ${+}0.15$ to ${+}0.41$, centered CLIP lift ${+}0.39$ to
${+}0.77$). Against Matryoshka, HaarSAE reconstructs ${\approx}2\times$
better at matched $k$ on the contrastive CLIP backbones but slightly
worse on ConvNeXt (by $0.004$--$0.012$ FVU). It also carries binary-tree
structure Matryoshka lacks: on that axis, Matryoshka sits at the flat SAE
chance level.

\subsection{The decisive control: is the structure specific to training?}
\label{sec:ablations}
The obvious challenge to our results so far is whether a flat SAE plus post-hoc \emph{reordering}
of leaves recovers the same regions. To address this question, we cluster the trained
$\lambda\!\equiv\!0$ SAE atoms into a balanced binary tree by the same Haar
mean-recursion and relabel it (reconstruction-invariant). We then run the full
battery of tests over five arms: HaarSAE, the clustered flat SAE, identity and
random-permutation nulls, and HaarSAE reclustered on itself. We repeat each test with $5$ seeds and report
mean\,$\pm$\,$95\%$ CI, paired HaarSAE$-$flat-clustered. Clustering directly
maximises sibling correlation, so the discriminating tests are the ones it
does \emph{not} optimise (CLIP lift, stability, ablation). \emph{(i)}
Reconstruction is at parity ($\FVU\!\approx\!0.210$). \emph{(ii)} HaarSAE
holds a significant advantage on CLIP semantic lift over the
\emph{strongest} control (paired $\Delta{=}{+}0.097{\pm}0.017$ centered,
${+}0.019{\pm}0.002$ raw, CIs excluding zero; survives near-optimal
sorted-edge clustering, $+0.559$ vs.\ $+0.623$; transfers to ViT-B/16,
$\Delta{=}{+}0.101$). \emph{(iii)} Ablation selectivity and coarse stability
are \emph{not} HaarSAE-specific: the clustered flat SAE matches or beats
them (e.g.\ $9.8\times$ vs.\ $8.1\times$ at $h{=}10$, on the battery's
shared random control), being properties of any coherent co-active cluster.
The nulls collapse to chance, confirming a tree is needed. What the
Haar \emph{training} adds beyond reordering is the \emph{semantic}
alignment of the neighbourhoods, not their ablation selectivity -- a
seed-reproducible structural signal \citep{gerasimov2026seed}.

\section{Conclusions and limitations}
\label{conclusions}

The main claim is deliberately narrow: a top-$k$ SAE acquires a tree
topology with semantic locality from a training-time regulariser, at
negligible reconstruction cost.

HaarSAE shows that an SAE's hierarchy need not be architectural: a single
Haar-wavelet proximity loss on sibling profiles, grown early and annealed
away, leaves a flat top-$k$ SAE's forward pass, decoder, sparsity rule and
inference code untouched yet endows the learned dictionary with a
binary-tree geometry at negligible reconstruction cost. Our controls show
that ablation selectivity and coarse stability follow from any coherent
cluster, whereas the training-specific property is the \emph{semantic}
alignment of the neighbourhoods. 

\paragraph{Limitations.}
Our evidence is confined to vision backbones and the \texttt{[CLS]}
token; whether the recipe induces useful trees in language-model SAEs or
on patch-level tokens is open. The semantic-lift magnitude is
normalisation-dependent (Sec.~\ref{ssec:semantic-eval}), so we read it
comparatively, not as a calibrated score. The structure is local, and we do
not show parent-child generalisation. The tree is fixed, binary and balanced,
so concepts whose branching is not a power of two must spread across sibling
groups; re-clustering the trained dictionary beats it on mid-level stability
and ablation selectivity. Without the Haar loss, the structure decays slowly
under further training. Turning the multi-scale address into a
steering and circuit-analysis tool remains future work.

\section*{Acknowledgments}
The work of Marcin Kurdziel was funded by National Science Centre, Poland, grant number 2023/49/B/ST6/01458. The work of Marek \'Smieja was funded by National Science Centre, Poland, grant number 2022/45/B/ST6/01117. 
The work of Jacek Tabor was supported by the Foundation for Polish Science (FNP) grant `Centre for Credible AI' No. FENG.02.01-IP.05-0058/24. The work of Łukasz Struski was supported by the National Science Centre, Poland, grants no. 2023/49/B/ST6/01137.  
Some experiments were performed on servers purchased with funds from the flagship project entitled ``Artificial Intelligence Computing Center Core Facility'' from the DigiWorld Priority Research Area within the Excellence Initiative -- Research University program at Jagiellonian University in Kraków. We also gratefully acknowledge Polish high-performance computing infrastructure PLGrid (HPC Center: ACK Cyfronet AGH) for providing computer facilities and support within computational grant no. PLG/2026/019988.

\bibliography{refs}

\clearpage
\setcounter{figure}{0}
\setcounter{table}{0}
\setcounter{footnote}{0}
\renewcommand{\thefigure}{S\arabic{figure}}
\renewcommand{\thetable}{S\arabic{table}}

\section*{Supplementary Material}

\noindent This supplement collects the qualitative figures and extended
tables that the main paper points to but has no room for. It is organised
around the paper's five claims, not as a list of leftovers. Section
\ref{app:geometry} shows \emph{what the concept neighbourhoods actually
look like} on the H-tree and in pixel space; Sec.~\ref{app:schedule}
opens up the \emph{reverse-anneal schedule} with the full $\lambda$-sweep
trajectory and the direction ablation; Sec.~\ref{app:stability} gives
the \emph{same-class stability} numbers in full; Sec.~\ref{app:control}
tabulates the \emph{five-arm decisive control} in full and replicates it on
a second backbone; Section
\ref{app:backbones} reports \emph{generalisation across six backbones} and
the shared-axis Matryoshka comparison;
Sec.~\ref{app:pyramid} extends the per-node readout into a
\emph{concept pyramid at every internal node}; Sec.~\ref{app:htree}
documents the \emph{H-tree layout} used throughout for visualisation; and
Sec.~\ref{app:review} collects \emph{additional experiments}.
Every result uses the single headline checkpoint (frozen ViT-S/16
\texttt{[CLS]}, $\nleaf{=}8192$, $k{=}32$, reverse anneal
$\lambda{:}4\!\to\!0$) unless a backbone or a seed count is named; nothing
here is re-tuned or cherry-picked.

\appendix

\section{Training setup}
\label{app:training}

We train HaarSAE on the \texttt{[CLS]} token of a frozen ViT-S/16
(\texttt{augreg\_in21k\_ft\_in1k}) over ImageNet-1k \citep{deng2009imagenet}
($1{,}281{,}167$ train and $50{,}000$ held-out validation embeddings,
$D{=}384$). Inputs are scaled to $\E\|v\|_{2}=\sqrt{D}$, and the decoder
columns of $W_{\text{dec}}$ are renormalised to unit norm after every step.
We optimise with AdamW, learning rate $10^{-3}$, batch size $4096$, for $800$
epochs. The default configuration is depth $d{=}13$ ($\nleaf{=}8192$),
matched against an $8192$-atom flat baseline, at $k{=}32$ active atoms. Unless
stated otherwise we use the activation-space Haar formulation
(Sec.~\ref{ssec:haar}) under the reverse-anneal schedule
(Sec.~\ref{ssec:revann}), with $\lambda$ decreasing linearly from $4$ to $0$
over the $800$ epochs; the flat baseline is the same recipe at
$\lambda\!\equiv\!0$, and fixed-$\lambda$ runs are the alternative reported in
Sec.~\ref{ssec:lambda-sweep}.

\paragraph{Cached-activation protocol.}
Following standard SAE practice
\citep{rajamanoharan2024gated,bussmann2024matryoshka}, we
extract the \texttt{[CLS]} activations \emph{once} and train every model on
the cached vectors -- no augmentations, no per-epoch base-model forward
passes. This makes $800$-epoch training affordable and keeps the comparison
free of base-model cost; it applies identically to HaarSAE and every baseline.

\paragraph{Training cost.}
The Haar proximity loss is a single vectorised $O(B\nleaf)$ pass, adding a
fraction of order $1/D\!\approx\!0.26\%$ FLOPs over the encoder GEMM
$O(B\nleaf D)$. Empirically, $800$ epochs of HaarSAE on a DGX H100 take
$24$\,min $16$\,s vs.\ $24$\,min $02$\,s for the $\lambda\!\equiv\!0$ baseline
at matched seed and budget -- a $0.97\%$ overhead, within run-to-run noise.

\section{What the concept neighbourhoods look like}
\label{app:geometry}

\begin{figure}[!htb]
\centering
\includegraphics[width=\columnwidth]{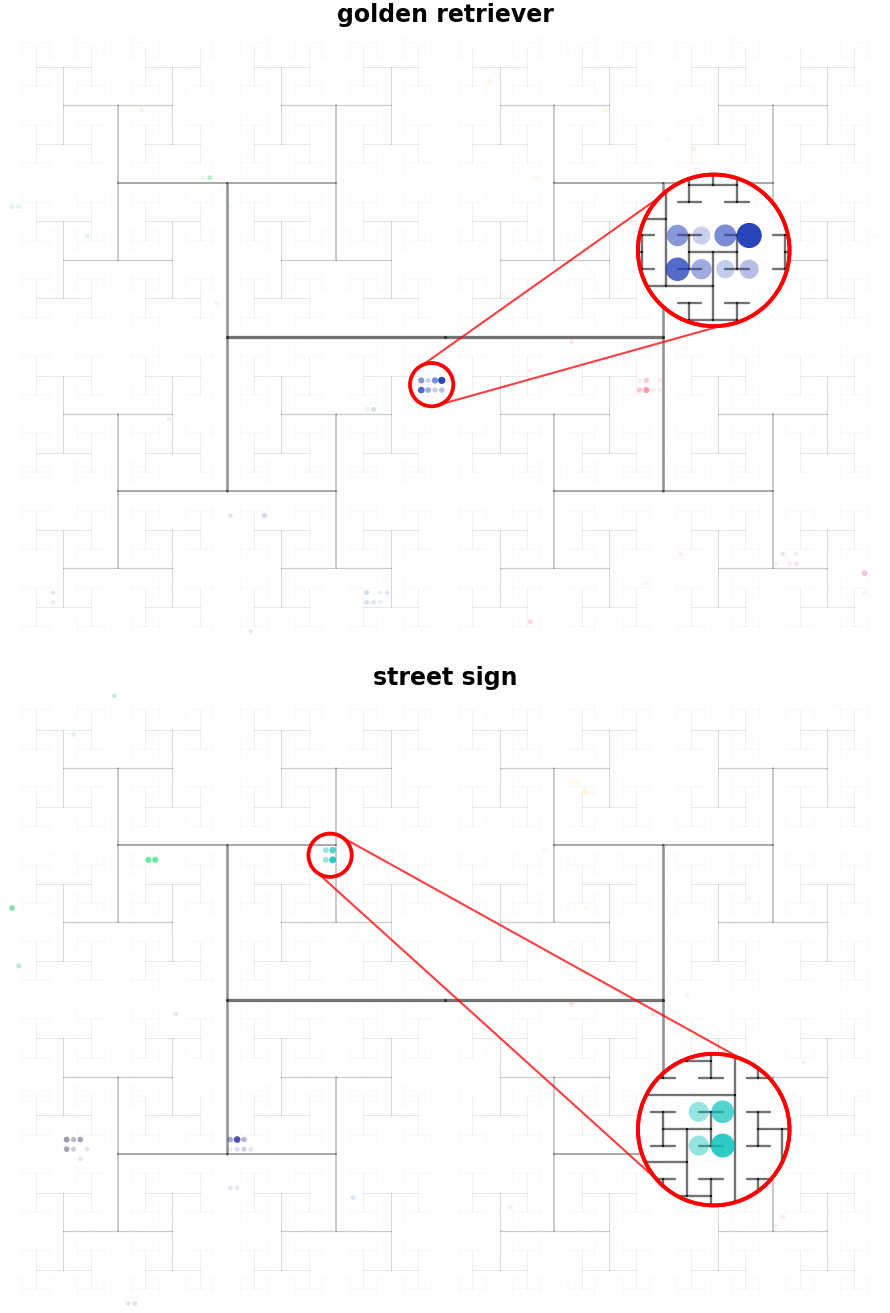}
\caption{\textbf{Concepts appear as neighbourhoods, not single
leaves.} For each class, the $\nleaf=8192$ leaves of our depth-$13$
dictionary are placed at fixed H-tree positions and coloured by their
root-to-leaf paths (siblings get nearly identical colours). A leaf is
rendered if it appears in the hard top-$32$ active set for at least
$10\%$ of $1000$ training images. The active sets are not diffuse;
they form compact class-specific tree regions whose leaves are
interchangeable carriers of the concept. Ablating such a region
damages classification more than ablating random active atoms
(Sec.~\ref{ssec:downstream}).}
\label{fig:htree-class}
\end{figure}

The main paper argues, quantitatively, that a trained concept lives in a
\emph{subtree} of near-duplicate atoms rather than in a single leaf. This
section makes that claim visible. We first show that a single class signs
the dictionary with one compact tree region
(Fig.~\ref{fig:htree-class}), then ask whether \emph{related} classes
share regions (Sec.~\ref{app:dogs}), confirm on the input side that the leaves
of one region really fire on the same images (Sec.~\ref{app:topk-cluster}),
and finally verify in pixel space that they attend to the same content
(Sec.~\ref{app:dave}).

Fig.~\ref{fig:htree-class} is the qualitative counterpart of the main
paper's stability and ablation numbers: two unrelated classes (golden
retriever and street sign) light up neatly \emph{disjoint} H-tree regions,
each a compact patch of a fixed tree rather than a scatter of unrelated
indices. It is the object the abstract promises the analyst receives, made
literal. The rest of this section stress-tests it.

\subsection{Different dog breeds share dog-shaped clusters}
\label{app:dogs}

If the tree geometry is meaningful and not a labelling artefact, then
visually similar classes should occupy \emph{overlapping} neighbourhoods,
and a whole supercategory should leave a single recognisable footprint. We
test both, using the same per-class average of hard top-$32$ active leaves
as Fig.~\ref{fig:htree-class} ($1{,}000$ ImageNet train images per class,
no hand-picked thresholds, the same checkpoint as every other result).

\begin{figure*}[!htb]
\centering
\includegraphics[width=0.82\textwidth]{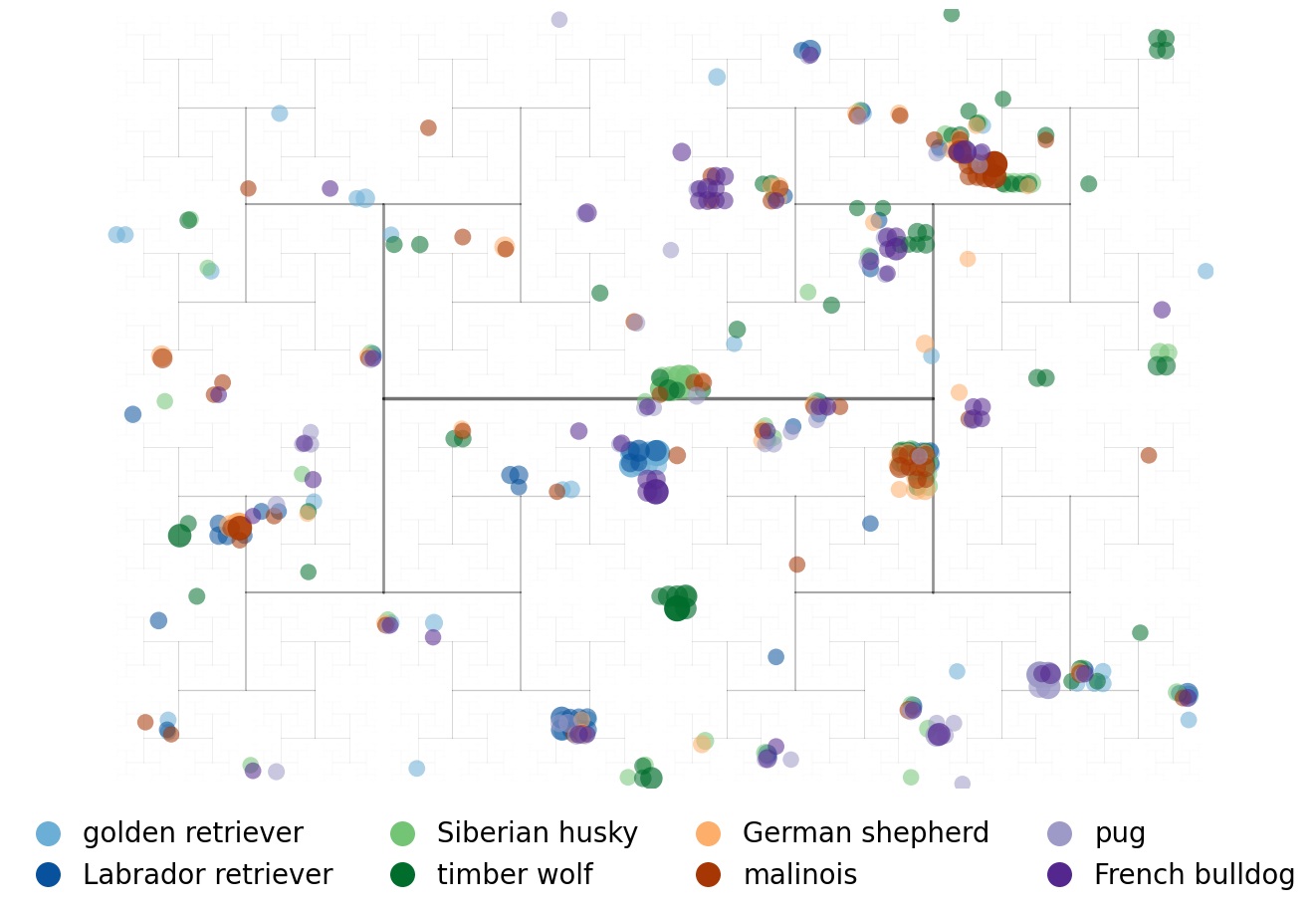}
\caption{\textbf{Four pairs of visually similar ImageNet classes
overlaid on one H-tree.} $\nleaf=8192$ leaves at fixed H-tree
positions (grey skeleton). Four pairs of classes are drawn in two
shades of the same hue: blue = retrievers (golden / Labrador),
green = wolf-like canids (Siberian husky / timber wolf), orange =
shepherds (German shepherd / Belgian malinois), purple =
brachycephalics (pug / French bulldog). A coloured dot at a leaf
means the class fired that leaf in $\geq 10\%$ of $1{,}000$
training images. Light and dark shades of the same hue stack at
the same tree positions: the dictionary has discovered the
within-pair visual kinship without supervision. Multi-hue leaves
mark general ``canid face'' neighbourhoods shared across pairs;
single-colour spots are class-specific atoms.}
\label{fig:appendix-dogs}
\end{figure*}

Fig.~\ref{fig:appendix-dogs} overlays the H-tree signatures of
eight ImageNet classes grouped into four visually similar pairs:
two yellow retrievers (golden retriever, Labrador retriever) in
shades of blue; the wolf-like canids Siberian husky and timber
wolf in shades of green; two shepherds (German shepherd, Belgian
malinois) in shades of orange; and two brachycephalic small dogs
(pug, French bulldog) in shades of purple. We include the
\emph{timber wolf} as a non-dog class to test whether the
dictionary's geometry is a pure ImageNet-label artefact (in which
case wolf would land far from the dog regions) or a genuine
visual-similarity geometry (in which case wolf should land near
husky). The H-tree response shows the latter: each pair's light
and dark shades stack at the same H-tree positions; the green
husky and green wolf dots co-localise, and the same is true for
each of the other three pairs. The flat-atom view would read each
class as ``a different set of $32$ indices that happens to also
recognise this kind of animal''; the H-tree view shows that the
sets are not independent draws - visually-related classes pile
up on a small handful of \emph{shared neighbourhoods} that the
dictionary has carved out under the Haar proximity, with
class-specific colour only at the periphery.

\begin{figure*}[!htb]
\centering
\includegraphics[width=0.82\textwidth]{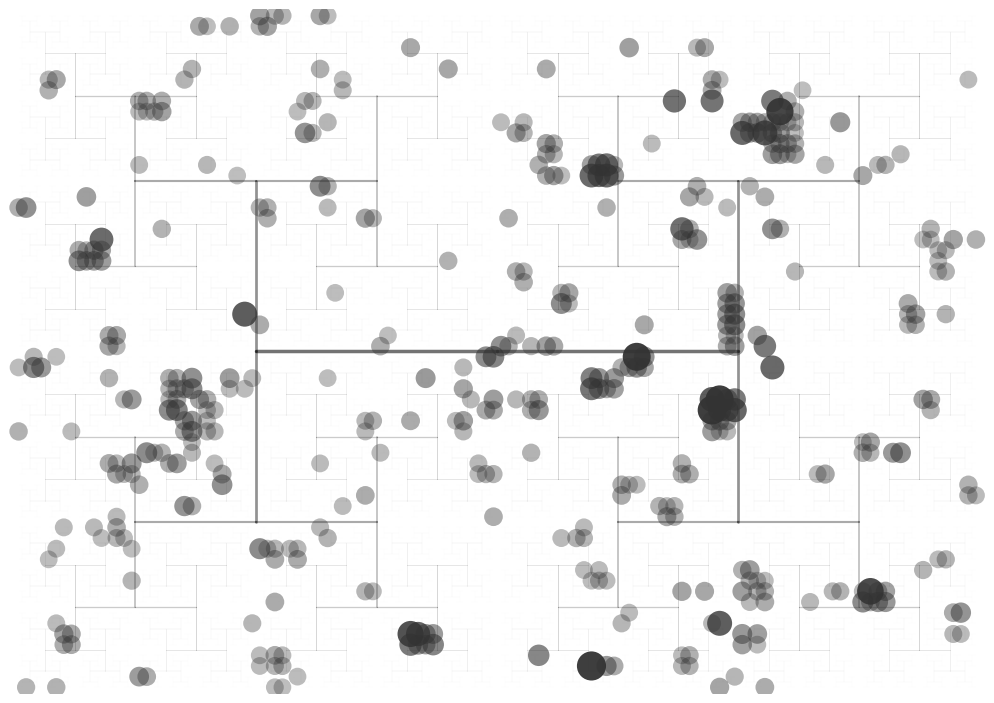}
\caption{\textbf{All $118$ ImageNet dog classes summed onto one
H-tree.} For each class in the ``Canidae'' range $151{-}268$ (every
breed plus dingo and dhole) we compute the per-leaf top-$32$
activation rate over $500$ training images, then \emph{sum} those
$118$ class-conditional patterns into a single grey-coloured H-tree
($441$ of $8{,}192$ leaves cross a $10\%$ threshold of the
most-shared leaf). Dark/large dots are leaves used by many
breeds; faint/small dots are used by fewer. The shared mass is not
diffuse: it concentrates into a handful of recognisable clusters
that recur across the tree. This is the supercategory footprint of
``dog'' in the learned dictionary - consistent and structured
across $118$ independent classes, none of which were told they
belong together.}
\label{fig:appendix-dogs-sum}
\end{figure*}

To check that the eight-breed pattern of Fig.~\ref{fig:appendix-dogs}
is not an artefact of breed selection, we repeat the experiment
with \emph{all} $118$ Canidae classes that ImageNet contains and
sum their top-$32$ activation indicators across every breed
(Fig.~\ref{fig:appendix-dogs-sum}). The aggregated mass is not
uniformly distributed over the dictionary; it occupies a handful of
compact H-tree neighbourhoods. The dictionary has discovered a
shared footprint of ``dog'' from $118$ ostensibly independent
classes - without any supervision telling it which classes belong
to the same family. (These figures use the same $10\%$ activation
threshold as the main paper; fainter shared mass at lower
frequencies exists but is not rendered, and a quantitative class-pair
overlap is left to future work that would chart the induced taxonomy.)

\subsection{Top-$9$ activating images per cluster leaf}
\label{app:topk-cluster}

Spatial compactness on the H-tree is necessary but not sufficient: the
leaves of a region must also fire on the \emph{same input content} for the
neighbourhood to be a single concept. We check this with the standard
SAE-interpretability protocol
\citep{oikarinen2023clipdissect,rao2024discover}:
for each individual leaf in a cluster we display the top-$9$ ImageNet
validation images that maximally activate it. No backprop, no attribution
- if the leaves of one subtree are a single redundantly-encoded feature
their top-activating sets should overlap heavily; if they merely sit near
each other but encode different content, the sets should diverge.

\paragraph{Which leaves?}
We re-derive both clusters with the exact algorithm used for the
loupe in Fig.~\ref{fig:htree-class}: aggregate the per-leaf
top-$32$ activation rate across $1{,}000$ training images of the
class, threshold at $15\%$ of the max-active leaf, density-score
active leaves within a window of radius $0.08$ in H-tree
coordinates, and keep all active leaves inside that window of the
highest-scoring leaf. The procedure returns
$\{2008,\dots,2015\}$ for golden retriever
($8$ consecutive integers, a complete depth-$10$ subtree of $8$
leaves rooted at the level-$10$ node with index $251$) and
$\{3324,\dots,3327\}$ for street sign ($4$ consecutive
integers, a complete depth-$11$ subtree). The
``spatial clusters'' in Fig.~\ref{fig:htree-class} are therefore
not just visually-near in the fractal layout; they are
single intact subtrees of the binary tree on which the Haar
regulariser is defined. We forward all $50{,}000$ validation images,
record post-ReLU activations at every cluster leaf, and take the top-$9$
per leaf.

\begin{figure*}[!htb]
\centering
\includegraphics[width=0.78\textwidth]{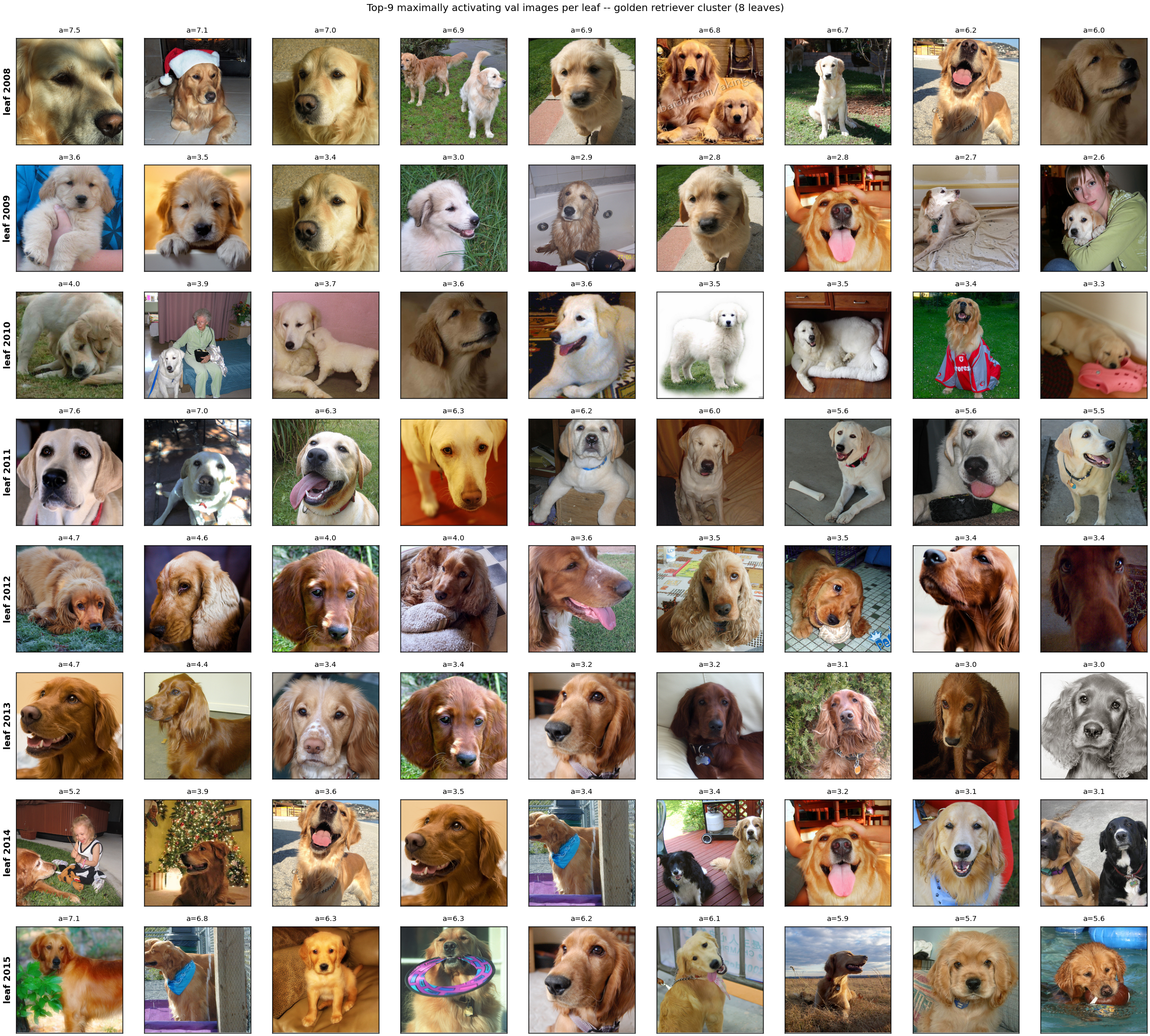}
\caption{\textbf{All $8$ golden-retriever cluster leaves fire on
the same kind of image - with subtle fur-colour sub-specialisation.}
Top-$9$ ImageNet validation images per leaf $i\in\{2008,\dots,2015\}$
of the depth-$10$ subtree (rows), ranked by post-ReLU SAE
activation. Every one of the $72$ thumbnails is a retriever-shaped
dog, so the eight leaves are reading the same broad concept.
Within that concept the leaves specialise softly along the
\emph{fur-colour} axis: $2008/2009/2011/2015$ pull classic yellow
golden retrievers; $2010$ prefers \emph{white} dogs (Samoyed and
white retrievers); $2012/2013$ prefer \emph{reddish} dogs
(Irish-setter-like); $2014$ a mixed-colour set. The cluster is a
single coherent feature (``retriever-shaped dog face'') with the
eight sibling leaves encoding fine-grained appearance differences
- exactly the multi-scale structure the Haar regulariser was
designed to produce.}
\label{fig:appendix-topk-dogs}
\end{figure*}

\begin{figure*}[!htb]
\centering
\includegraphics[width=0.78\textwidth]{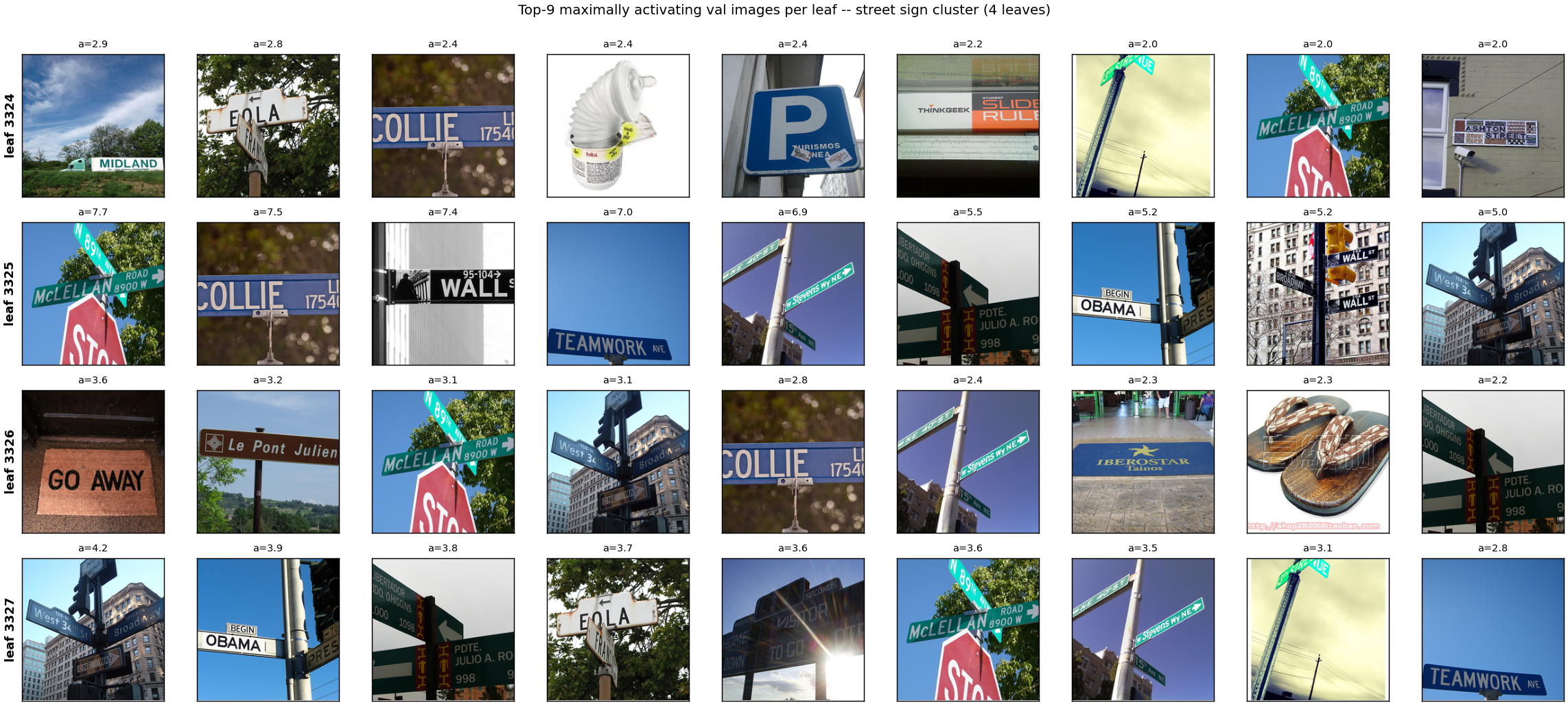}
\caption{\textbf{All $4$ street-sign cluster leaves fire on
text-bearing signage.} Top-$9$ ImageNet validation images per leaf
$i\in\{3324,\dots,3327\}$ of the depth-$11$ subtree (rows), same
protocol as Fig.~\ref{fig:appendix-topk-dogs}. The $36$
thumbnails are almost entirely street signs with visible printed
text (\emph{COLLIE}, \emph{OBAMA}, \emph{STOP}, \emph{TEAMWORK},
\emph{GO AWAY}, \emph{ILLINOIS AVE}, etc.). The four sibling leaves
agree on the broad concept (``planar sign with text in scene'')
and differ only in fine appearance (orientation, colour palette,
support pole). This is the same single-feature-per-subtree
phenomenon seen for golden retriever in
Fig.~\ref{fig:appendix-topk-dogs}, on a class whose visual
content is very different.}
\label{fig:appendix-topk-ss}
\end{figure*}

Figs.~\ref{fig:appendix-topk-dogs} and~\ref{fig:appendix-topk-ss}
together rule out the one failure mode that could make
Fig.~\ref{fig:htree-class} ambiguous: that magnified leaves are merely
spatially close but encode unrelated content. They do not. Every leaf in a
cluster fires on the same class-concept, and within-cluster differences are
visibly soft (fur colour for retrievers; sign orientation or palette for
signs) rather than categorical. This is the gold-standard interpretability
check \citep{oikarinen2023clipdissect} and it matches the H-tree-level
statistics of Sec.~\ref{ssec:downstream}: a concept is a small subtree of
near-duplicate atoms that gently disambiguate fine attributes, not one
atom.

\subsection{Pixel-space attribution with DAVE}
\label{app:dave}

The top-$9$ grids show the leaves agree on \emph{which images} fire them.
A stronger test is whether they agree on \emph{which pixels}: if the eight
retriever leaves are one feature, their attribution maps on a fixed image
should coincide.

\begin{figure*}[!htb]
\centering
\includegraphics[width=0.92\textwidth]{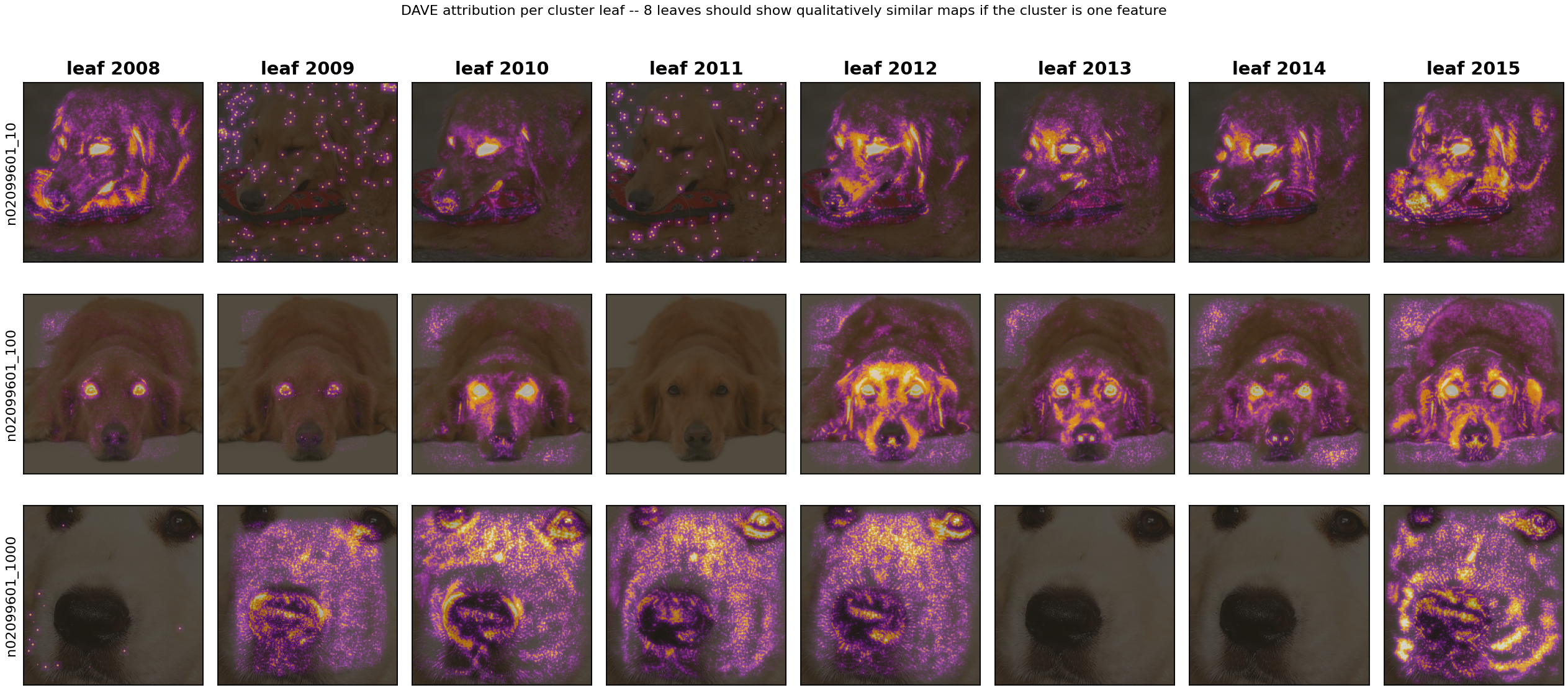}
\caption{\textbf{Per-leaf DAVE \citep{wrobel2026dave} attribution on
the golden-retriever cluster $\{2008,\dots,2015\}$ for three val
images.} Rows are images, columns are cluster leaves; heat overlays
are DAVE maps for that leaf's post-ReLU activation
(\texttt{noise\_alpha}$=0.1$). The eight leaves attend to the
\emph{same} image content - eyes, nose, fur boundary - on every
image, despite being eight separate atoms of a top-$32$ SAE.
Pixel-space confirmation of Fig.~\ref{fig:htree-class}.}
\label{fig:dave-cluster}
\end{figure*}

\begin{figure*}[!htb]
\centering
\includegraphics[width=0.92\textwidth]{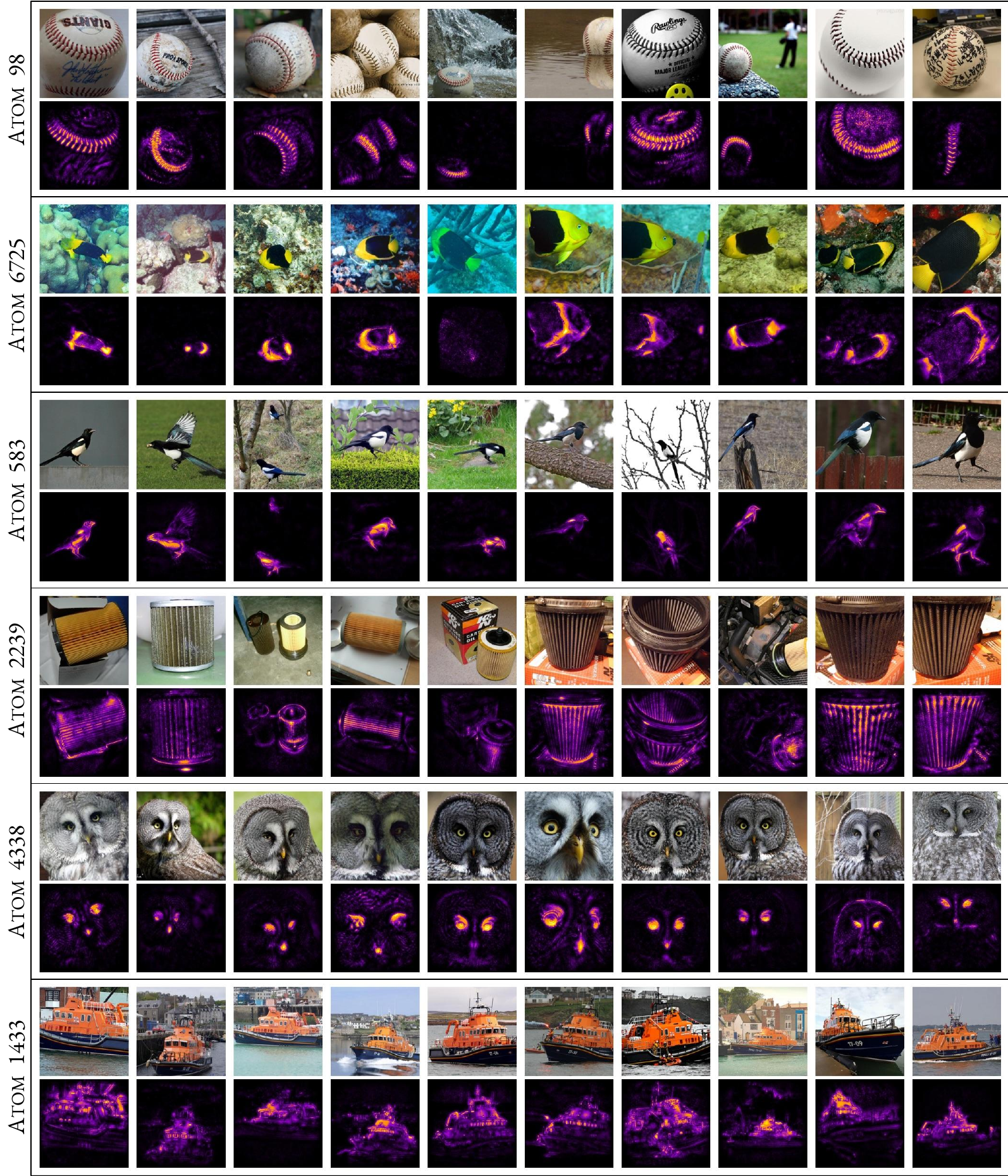}
\caption{Top 10 activating images for selected HaarSAE atoms (learned on top of a ViT-S/16-224 backbone) on the ImageNet-1K validation set, with DAVE \citep{wrobel2026dave} attribution maps. \textbf{The retrieved images are semantically consistent, and the corresponding DAVE attributions highlight the same discriminative visual patterns across different images, demonstrating that each atom captures a coherent concept.}}
\label{fig:dave-atoms}
\end{figure*}

\begin{figure*}[!htb]
\centering
\includegraphics[width=0.92\textwidth]{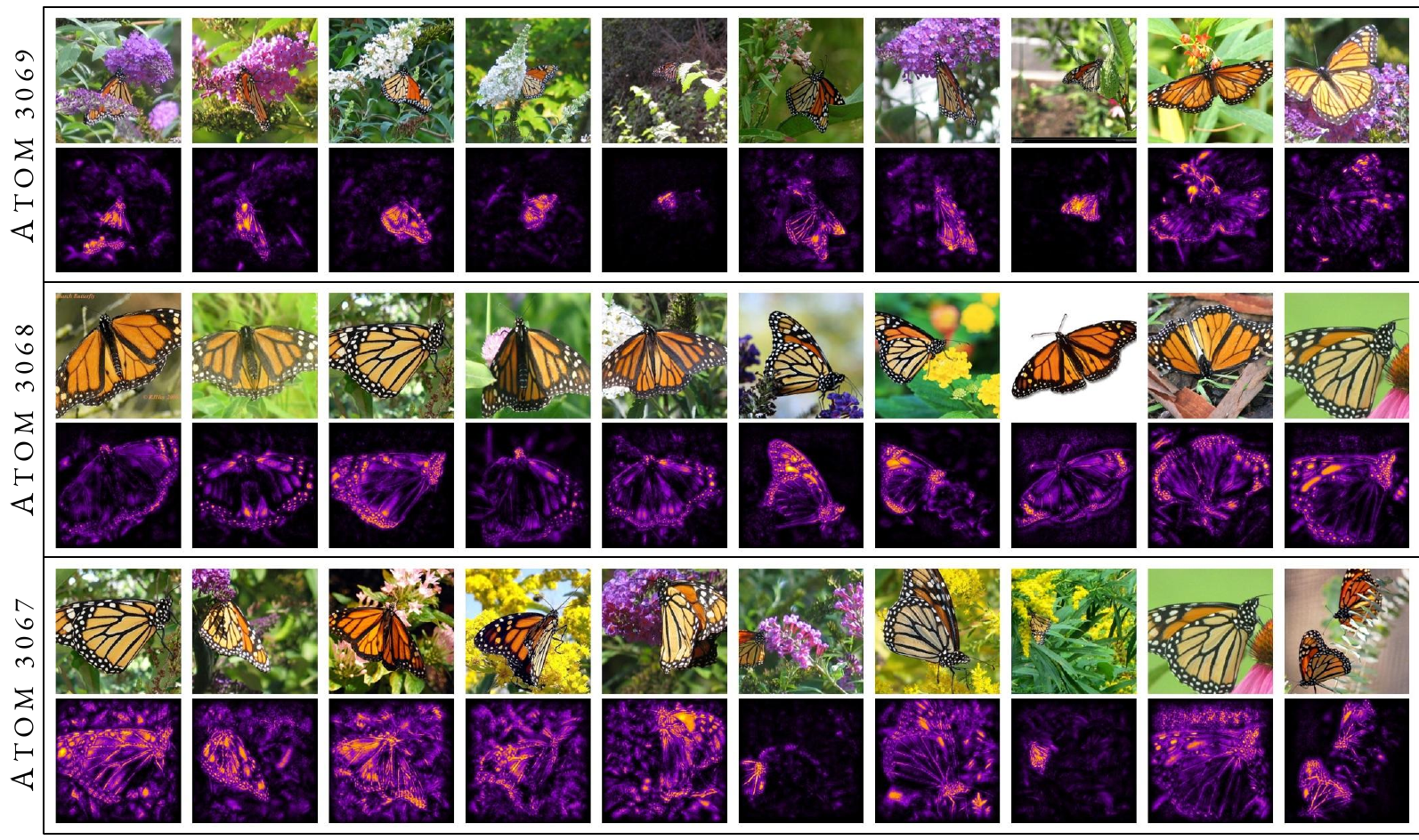}
\caption{Example of Monarch butterfly atoms cluster with DAVE \citep{wrobel2026dave} attribution maps. \textbf{Neighboring atoms attend to the same object parts and visual structures, showing that the hierarchical regularization encourages semantically related concepts to be represented by adjacent leaves.}}
\label{fig:clusters1}
\end{figure*}

\begin{figure*}[!htb]
\centering
\includegraphics[width=0.92\textwidth]{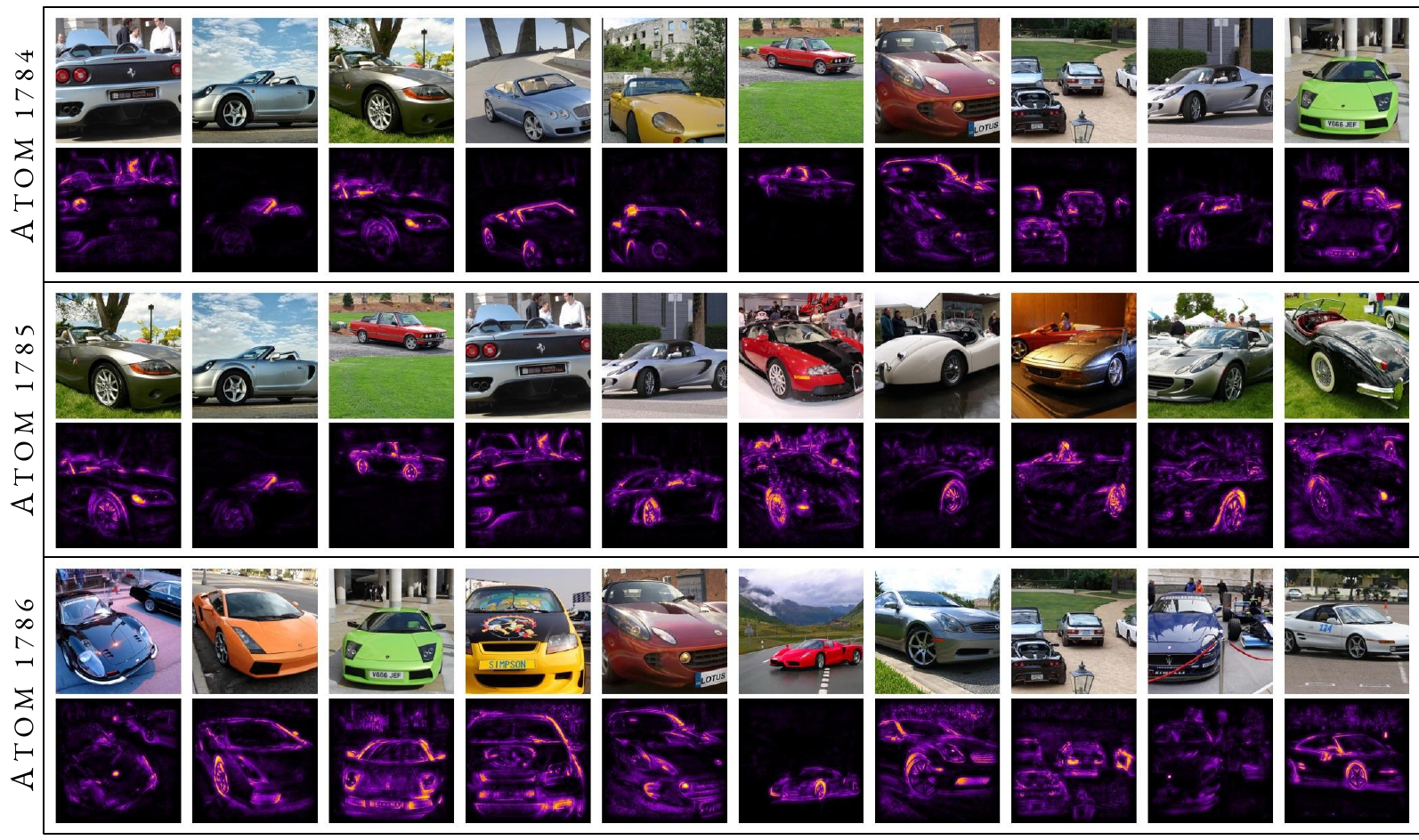}
\caption{Example of Sports car atoms cluster with DAVE \citep{wrobel2026dave} attribution maps. \textbf{Neighboring atoms attend to the same object parts and visual structures, showing that the hierarchical regularization encourages semantically related concepts to be represented by adjacent leaves.}}
\label{fig:clusters2}
\end{figure*}

Fig.~\ref{fig:dave-cluster} confirms it: the per-leaf maps land on the
same object parts (eyes, nose, fur boundary) across all eight leaves and
all three images. We use the DAVE method of \citet{wrobel2026dave} with the
ViT-S-tuned noise level $\alpha=0.1$ recommended there. We also tried
Grad-CAM, $|\nabla|$-saliency, and the relevance propagation of
\citet{chefer2021transformer}; all three are known to localise less crisply
on ViTs than on CNNs
\citep{chefer2021transformer,abnar2020quantifying,wrobel2026dave}, and in
our setup gave diffuse saliency, attention ``register'' corner-artefacts,
or noisy bilateral-filter patterns. The \emph{relative} within-cluster
statement (the per-leaf maps coincide) survives under all of them; only the
absolute localisation varies. The method-independent top-$K$ grids of
Sec.~\ref{app:topk-cluster} therefore remain our primary evidence, with DAVE as
a pixel-space corroboration.

We additionally visualized the top-$10$ activating images for randomly selected HaarSAE atoms (Fig.~\ref{fig:dave-atoms}). Beyond the semantic consistency of the retrieved images, DAVE highlights highly similar discriminative visual patterns across different samples, indicating that each individual atom captures a coherent visual concept rather than merely a semantic category.

Finally, we applied the same analysis to groups of nearby atoms discovered in the learned Haar tree (Figs.~\ref{fig:clusters1} and~\ref{fig:clusters2}). Across all examples, neighboring atoms consistently attend to the same object parts and visual structures, providing qualitative evidence that the hierarchical regularization encourages semantically related concepts to be represented by adjacent leaves.

\section{The reverse-anneal schedule, in depth}
\label{app:schedule}

The main paper's headline is that the hierarchy is anchored early and the
reconstruction is sharpened late, so \emph{when} the proximity acts matters
more than its exact strength. This section gives the two pieces of evidence
that do not fit in the body: the full trajectory the single reverse-anneal
run traces (Sec.~\ref{app:sweep}), and the forward-anneal ablation that shows
the direction is load-bearing (Sec.~\ref{app:fwd-anneal}).

\subsection{The $\lambda$-sweep trajectory}
\label{app:sweep}

\begin{figure*}[!htb]
\centering
\includegraphics[width=0.92\textwidth]{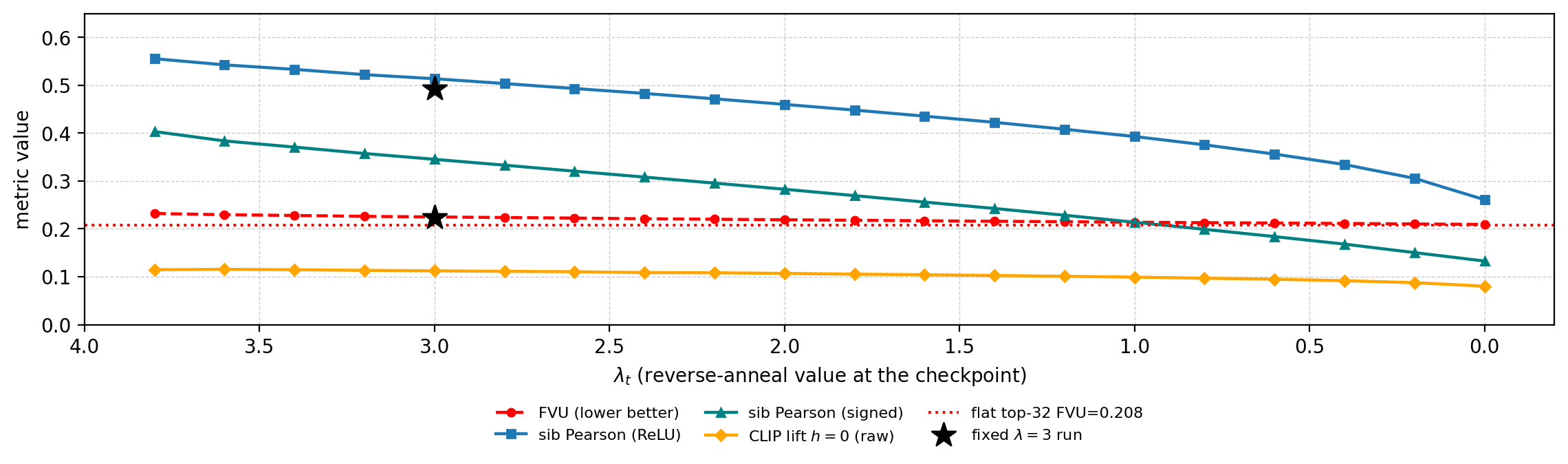}
\caption{Reverse-anneal trajectory ($\lambda{:}4\!\to\!0$, $800$
epochs), checkpointed every $40$ epochs. $x$-axis runs right-to-left in
epoch order, so reading left-to-right is the SAE getting more
reconstructive and less structured. The $\FVU$ trajectory (red) approaches
the flat top-$32$ baseline ($0.208$, dotted) as $\lambda\!\to\!0$; sibling
Pearson and the raw CLIP lift fall but stay positive. The black stars at
$\lambda{=}3$ mark the fixed-$\lambda$ control (higher FVU and higher
sibling correlation than the like-$\lambda$ point of the reverse run). A
user can stop the anneal at any epoch to pick a point on this curve.}
\label{fig:lambda-sweep}
\end{figure*}

Because a single reverse-anneal run \emph{visits} every $\lambda$ between
$4$ and $0$, its periodic checkpoints trace the whole
reconstruction/structure trade-off for the price of one training run
(Fig.~\ref{fig:lambda-sweep}). Walking the checkpoints from
$\lambda\!\approx\!3.8$ down to $0$, leaf FVU falls monotonically
($0.232\!\to\!0.225\!\to\!0.223\!\to\!0.214\!\to\!0.209$) while the
sibling ReLU Pearson decays in lock-step
($0.555\!\to\!0.514\!\to\!0.493\!\to\!0.393\!\to\!0.260$) and the raw CLIP
lift eases from $0.115$ to $0.080$. The last-epoch endpoint is the
negligible-cost point reported in the main paper: FVU $0.209$, within run-to-run
noise of the flat baseline $0.208$, with a substantial residual structural
signature intact.

Two comparisons on this curve are worth drawing out. First, an intermediate
snapshot around ep~280 ($\lambda\!\approx\!2.6$, FVU $0.223$, sibling ReLU
$+0.493$) matches a \emph{fixed}-$\lambda{=}3$ control (FVU $0.224$, sibling
$+0.493$) at strictly lower reconstruction cost, so a practitioner who wants
more structure can simply stop the anneal early rather than launch a
separate run. Second, training fresh runs from different starting points
$\lambda_0\!\in\!\{1,2,4,8,16\}$ shows that retained structure rises
monotonically with $\lambda_0$ but so does endpoint FVU:
$\lambda_0{=}4$ (FVU $0.209$) is the \emph{largest} start still within
$0.001$ of the flat baseline, whereas $\lambda_0{=}8,16$ retain more
structure but leave that ``free'' band (FVU $0.210, 0.212$). $\lambda_0{=}4$
is thus the knee of the free-reconstruction frontier, not an arbitrary
choice.

\subsection{Forward anneal $0\!\to\!4$: a critical ablation}
\label{app:fwd-anneal}

If direction is truly the active ingredient, running the \emph{same} linear
ramp backwards - starting at $\lambda{=}0$ and finishing at $\lambda{=}4$,
same total compute, same set of visited $\lambda$ values - should behave
very differently. It does.

\begin{table*}[t]
\centering
\begin{tabular}{lcccc}
\toprule
schedule & $\FVU$ & sibling ReLU & CLIP $s{=}0$ & CLIP $s{=}1$ \\
\midrule
\textbf{reverse anneal $4\!\to\!0$ (ours)}
  & $\mathbf{0.209}$ & $+0.260$ & $\mathbf{+0.623}$ & $\mathbf{+0.412}$ \\
forward anneal $0\!\to\!4$ (ablation)
  & $0.229$ & $\mathbf{+0.309}$ & $+0.404$ & $+0.135$ \\
\bottomrule
\end{tabular}
\caption{Schedule-direction ablation: reverse anneal (ours) vs.\ forward
anneal at equal compute and identical visited $\lambda$ values (CLIP lifts
mean-centered, as in Fig.~\ref{fig:structure}; $s$ is height above the leaf,
$s{=}d-h$). Bold marks the better value per
metric (FVU lower; correlation/CLIP higher). Forward annealing reaches even
higher sibling correlation but pays higher FVU and collapses the
CLIP-semantic lift up the tree ($s{=}1$, one level above the leaf).}
\label{tab:fwd-anneal}
\end{table*}

The forward run (Tab.~\ref{tab:fwd-anneal}) is worse on reconstruction and
on semantics, but \emph{not} on the sibling correlation it directly
optimises: FVU is $+0.020$ higher ($0.229$ vs.\ $0.209$), the mean-centered
CLIP lift at the first internal level is roughly $3\times$ lower ($+0.135$
vs.\ $+0.412$) and has largely collapsed by the second, yet the endpoint
sibling Pearson is actually \emph{higher} than the reverse run after full
relaxation ($+0.309$ vs.\ $+0.260$). This is the sharpest statement of the
paper's thesis: raw sibling co-activation is easy to manufacture and is
\emph{not} what distinguishes a good hierarchy; the semantic alignment of
the neighbourhoods is, and only the reverse direction produces it. The
mechanism matches Sec.~\ref{ssec:revann}: under forward anneal the model
commits to an arbitrary dictionary in the early low-$\lambda$ phase and
cannot reorganise when structural pressure finally arrives; sibling
correlation is mechanically enforceable at the end (since $\lambda$ is
large), but the semantic content is locked into the earlier-trained weights
and never recovers. Reverse annealing has no such failure mode: structure
forms first, while the encoder is near random init and free to move.

\section{Same-class stability, in full}
\label{app:stability}

The main paper reports the endpoints of the stability analysis; the full
table is below. For each class we take up to $300$ val-image pairs, project
each active leaf to its level-$h$ subtree, and measure how often the two
top-$1$ leaves land in the same subtree and how much the projected top-$32$
sets overlap.

\begin{table}[t]
\centering
\small
\begin{tabular}{rrccc}
\toprule
$h$ & $\#$ sub. & top-$1$ & lift & Jaccard \\
\midrule
$13$ (leaves) & $8192$ & $0.276$ & $\mathbf{2259}\times$ & $\mathbf{0.092}$ \\
$11$ & $2048$ & $0.377$ & $773\times$ & $0.114$ \\
$\phantom{0}9$  & $\phantom{0}512$  & $0.412$ & $211\times$ & $0.139$ \\
$\phantom{0}7$  & $\phantom{0}128$  & $0.416$ & $\phantom{0}53\times$ & $0.206$ \\
$\phantom{0}5$  & $\phantom{00}32$   & $0.429$ & $\phantom{0}14\times$ & $0.455$ \\
$\phantom{0}4$  & $\phantom{00}16$   & $0.443$ & $\phantom{00}7\times$ & $\mathbf{0.704}$ \\
$\phantom{0}3$  & $\phantom{000}8$    & $0.481$ & $\phantom{000}4\times$ & $0.932$ \\
$\phantom{0}2$  & $\phantom{000}4$    & $0.557$ & $\phantom{000}2\times$ & $0.997$ \\
\bottomrule
\end{tabular}
\caption{Same-class agreement across up to $300$ val-image pairs per class,
by level $h$: fraction of pairs whose top-$1$ active leaf maps to the same
level-$h$ subtree (top-$1$), its lift over chance, and the Jaccard overlap
of the projected top-$32$ subtree sets. $\#$ sub.\ is the number of
subtrees at level $h$.}
\label{tab:stability}
\end{table}

\begin{table*}[t]
\centering
\small
\begin{tabular}{rrcccc}
\toprule
$h$ & sub.\ size & atoms abl. & drop, subtree & drop, random & \textbf{ratio} \\
\midrule
4  & $512$ & $5.6$ & $0.199$ & $0.077$ & $\mathbf{2.58}\!\pm\!0.07\times$ \\
6  & $128$ & $3.7$ & $0.196$ & $0.050$ & $\mathbf{3.93}\!\pm\!0.13\times$ \\
8  & $\phantom{0}32$  & $3.1$ & $0.208$ & $0.040$ & $\mathbf{5.17}\!\pm\!0.06\times$ \\
10 & $\phantom{00}8$  & $2.9$ & $0.218$ & $0.036$ & $\mathbf{6.05}\!\pm\!0.08\times$ \\
\bottomrule
\end{tabular}
\caption{Subtree ablation on ViT-S/16, the per-level numbers behind
Fig.~\ref{fig:causal} of the main paper: accuracy drop from ablating the
dominant level-$h$ subtree's active leaves vs.\ the same number drawn from the
strict ``rest of the top-$32$'' set, and their selectivity ratio
(mean\,$\pm$\,std over $3$ seeds). Reference accuracies: raw \texttt{[CLS]}
$0.764$; SAE reconstruction without ablation $0.768$; drops measured from the
latter. This strict rest-of-top-$32$ control is distinct from the battery's
shared random-ablation control in Tab.~\ref{tab:control-arms}.}
\label{tab:causal-supp}
\end{table*}

Tab.~\ref{tab:stability} tells a two-part story. At the leaves, two images
of one class share only $9\%$ of their top-$32$ atoms and agree on their
single top leaf just $28\%$ of the time - the flat-atom report is genuinely
unstable across instances. But the \emph{lift over chance} is enormous
($2259\times$ at the leaves): the agreement, though low in absolute terms,
is wildly non-random. As we coarsen, the projected sets converge fast
($70\%$ shared subtrees at $h{=}4$, $93\%$ at $h{=}3$), so the stable object
is the neighbourhood, not the leaf. One caveat we flag honestly: the raw
coarse-level Jaccard is partly a \emph{coarsening} artefact - with only
$2^{h}$ subtrees any tree, even a random one, reaches $\approx\!0.79$ at
$h{=}4$. The structure-specific quantity is therefore the
cross-class-normalised Jaccard-\emph{lift} (same-class minus cross-class
overlap); under it HaarSAE keeps a small but significant edge at the fine
levels ($h{=}13/11/9$), while the eye-catching coarse figures are a property
any balanced tree would share. The decisive control in the main paper
(Sec.~\ref{sec:ablations}) uses exactly this normalised lift; its full per-arm
and paired tables are in Sec.~\ref{app:control}.

\section{The decisive control, in full}
\label{app:control}

The main paper (Sec.~\ref{sec:ablations}) summarises the decisive control in
prose; this section tabulates it. Five arms are compared: \emph{HaarSAE}
(the reverse-anneal model with its trained tree), \emph{flat-clustered}
(the $\lambda{\equiv}0$ SAE reordered into a balanced binary tree by the
same Haar mean-recursion; the strongest control), \emph{flat-identity}
(the $\lambda{\equiv}0$ SAE with its arbitrary index order),
\emph{haar-random} (HaarSAE with its leaves randomly permuted; the
destroy-the-tree null), and \emph{haar-clustered} (HaarSAE reclustered on
itself; a sanity check that clustering recovers a tree that is really
there). Every arm is evaluated over five independently trained seeds;
Tab.~\ref{tab:control-arms} reports mean\,$\pm$\,$95\%$ CI per arm, and
Tab.~\ref{tab:control-paired} the per-seed \emph{paired}
HaarSAE$-$flat-clustered differences the main paper quotes. The ablation
ratios here use the battery's shared random-ablation control, not the
strict rest-of-top-$32$ control of the main paper's ablation table
(Tab.~\ref{tab:causal-supp}); the two definitions differ, as flagged in
Sec.~\ref{sec:ablations}.

\begin{table*}[t]
\centering
\small
\begin{tabular}{lccccc}
\toprule
metric & HaarSAE & flat-clust. & flat-id. & haar-rand. & haar-clust. \\
\midrule
FVU (lower better) & $0.210\pm0.000$ & $\mathbf{0.208}\pm0.000$ & $\mathbf{0.208}\pm0.000$ & $0.210\pm0.000$ & $0.210\pm0.000$ \\
sibling ReLU corr. & $\mathbf{+0.260}\pm0.004$ & $+0.192\pm0.002$ & $+0.001\pm0.000$ & $+0.000\pm0.000$ & $+0.250\pm0.005$ \\
CLIP lift, leaf (centered) & $\mathbf{+0.621}\pm0.014$ & $+0.524\pm0.004$ & $+0.004\pm0.004$ & $-0.002\pm0.004$ & $+0.607\pm0.012$ \\
CLIP lift, leaf (raw) & $\mathbf{+0.079}\pm0.001$ & $+0.061\pm0.001$ & $+0.000\pm0.000$ & $-0.000\pm0.000$ & $\mathbf{+0.079}\pm0.001$ \\
\midrule
Jaccard-lift $h{=}13$ & $\mathbf{+0.089}\pm0.000$ & $+0.077\pm0.000$ & $+0.077\pm0.000$ & $\mathbf{+0.089}\pm0.000$ & $\mathbf{+0.089}\pm0.000$ \\
Jaccard-lift $h{=}11$ & $\mathbf{+0.102}\pm0.000$ & $+0.083\pm0.000$ & $+0.076\pm0.000$ & $+0.088\pm0.001$ & $+0.099\pm0.000$ \\
Jaccard-lift $h{=}9$  & $+0.103\pm0.001$ & $+0.098\pm0.000$ & $+0.075\pm0.000$ & $+0.086\pm0.001$ & $\mathbf{+0.117}\pm0.001$ \\
Jaccard-lift $h{=}7$  & $+0.094\pm0.002$ & $+0.114\pm0.001$ & $+0.067\pm0.000$ & $+0.077\pm0.001$ & $\mathbf{+0.137}\pm0.001$ \\
Jaccard-lift $h{=}5$  & $+0.060\pm0.002$ & $+0.104\pm0.002$ & $+0.035\pm0.001$ & $+0.041\pm0.002$ & $\mathbf{+0.127}\pm0.002$ \\
Jaccard-lift $h{=}4$  & $+0.024\pm0.001$ & $+0.076\pm0.002$ & $+0.010\pm0.001$ & $+0.012\pm0.001$ & $\mathbf{+0.098}\pm0.002$ \\
Jaccard-lift $h{=}3$  & $+0.002\pm0.001$ & $+0.034\pm0.002$ & $+0.000\pm0.000$ & $+0.000\pm0.000$ & $\mathbf{+0.052}\pm0.003$ \\
Jaccard-lift $h{=}2$  & $+0.000\pm0.000$ & $+0.005\pm0.001$ & $-0.000\pm0.000$ & $+0.000\pm0.000$ & $\mathbf{+0.012}\pm0.002$ \\
\midrule
ablation ratio $h{=}4$  & $3.14\pm0.29$ & $3.17\pm0.10$ & $1.01\pm0.08$ & $1.01\pm0.04$ & $\mathbf{3.64}\pm0.07$ \\
ablation ratio $h{=}6$  & $5.01\pm0.43$ & $4.73\pm0.09$ & $0.98\pm0.07$ & $0.99\pm0.05$ & $\mathbf{5.70}\pm0.22$ \\
ablation ratio $h{=}8$  & $6.50\pm0.47$ & $7.07\pm0.37$ & $1.03\pm0.09$ & $1.03\pm0.22$ & $\mathbf{9.10}\pm0.30$ \\
ablation ratio $h{=}10$ & $8.08\pm0.85$ & $9.83\pm0.38$ & $0.96\pm0.09$ & $1.07\pm0.24$ & $\mathbf{12.81}\pm1.05$ \\
\bottomrule
\end{tabular}
\caption{The five-arm decisive control on ViT-S/16, mean\,$\pm$\,$95\%$ CI
over five seeds. Top block: reconstruction and the training-time structural
metrics (sibling ReLU Pearson at the sibling level; centered and raw CLIP
semantic lift at the leaf). Middle: cross-class-normalised stability
Jaccard-lift by level. Bottom: ablation (drop-subtree\,/\,drop-random) ratio by
level (the battery's shared random-ablation control). Bold marks the best
value per row (lowest FVU, highest otherwise; ties at the displayed
precision are all bolded). The two nulls
(flat-identity, haar-random) collapse to $\approx\!0$ lift and
$\approx\!1\times$ selectivity, confirming the metrics read the tree.}
\label{tab:control-arms}
\end{table*}

\begin{table}[t]
\centering
\small
\begin{tabular}{lrc}
\toprule
metric & $\Delta$ (mean\,$\pm$\,CI) & CI excl.\ $0$ \\
\midrule
sibling ReLU corr. & $+0.067\pm0.006$ & yes \\
CLIP lift, leaf (centered) & $+0.097\pm0.017$ & yes \\
CLIP lift, leaf (raw) & $+0.019\pm0.002$ & yes \\
\midrule
Jaccard-lift $h{=}13$ & $+0.012\pm0.000$ & yes \\
Jaccard-lift $h{=}11$ & $+0.018\pm0.000$ & yes \\
Jaccard-lift $h{=}9$  & $+0.005\pm0.001$ & yes \\
Jaccard-lift $h{=}7$  & $-0.020\pm0.002$ & yes \\
Jaccard-lift $h{=}5$  & $-0.044\pm0.003$ & yes \\
Jaccard-lift $h{=}4$  & $-0.052\pm0.003$ & yes \\
Jaccard-lift $h{=}3$  & $-0.031\pm0.002$ & yes \\
Jaccard-lift $h{=}2$  & $-0.005\pm0.001$ & yes \\
\midrule
ablation ratio $h{=}4$  & $-0.04\pm0.30$ & no \\
ablation ratio $h{=}6$  & $+0.29\pm0.38$ & no \\
ablation ratio $h{=}8$  & $-0.56\pm0.69$ & no \\
ablation ratio $h{=}10$ & $-1.75\pm1.06$ & yes \\
\bottomrule
\end{tabular}
\caption{Paired per-seed HaarSAE$-$flat-clustered differences
(mean\,$\pm$\,$95\%$ CI over five seeds); a CI excluding zero marks a
seed-robust difference. Positive $\Delta$ favours HaarSAE.}
\label{tab:control-paired}
\end{table}

The paired table is the paper's central quantitative claim, made explicit.
HaarSAE's advantage over the strongest reordering control is seed-robust on
the semantic lift in \emph{both} normalisation conventions
($+0.097\pm0.017$ centered, $+0.019\pm0.002$ raw) and on the fine-level
stability lift ($h{=}13/11/9$). At coarse levels ($h{\leq}7$) the stability
advantage reverses in the control's favour, and the ablation ratios show no
seed-robust difference at $h{=}4$--$8$ with the control ahead at $h{=}10$
($9.83$ vs.\ $8.08$), the split reported in
Sec.~\ref{sec:ablations}: ablation selectivity and coarse stability are
properties of any coherent co-active cluster, while the semantic alignment
of the neighbourhoods is specific to the Haar training.

\paragraph{Dictionary usage.}
The structure has a cost in dictionary usage. Over the $50{,}000$
val images, $990$ of the $8192$ HaarSAE atoms ($12.1\%$) never enter the hard
top-$32$ with a positive value, against $0$ for the flat $\lambda{\equiv}0$
baseline; but only $3$ HaarSAE atoms ($0.04\%$) are dead at the encoder (never
fire post-ReLU), so those $990$ are \emph{underused} - they respond but are
consistently outranked - rather than truly dead. The early high-$\lambda$
phase concentrates the top-$k$ budget onto a coherent sub-dictionary, and
because reconstruction is matched (Tab.~\ref{tab:control-arms}), the price of
the hierarchy is paid in dictionary utilisation, not in FVU. Over five
seeds the count is $1{,}129\pm102$ atoms ($13.8\%$;
Sec.~\ref{app:review}).

\subsection{A second backbone downstream: ViT-B/16}
\label{app:vitb}

The battery above is multi-seed on the supervised ViT-S/16. We re-run the
same five-arm battery on the larger
supervised ViT-B/16 backbone ($D{=}768$) to check that the HaarSAE-specific
effect transfers. This is a single-seed run, so we read it as directional
corroboration; the multi-seed ViT-S verdict is the one to trust. A
three-seed ViT-B/16 rerun is in Sec.~\ref{app:review}.

\begin{table}[t]
\centering
\small
\begin{tabular}{lcc}
\toprule
metric & HaarSAE & flat-clustered \\
\midrule
FVU (lower better)            & $0.215$ & $0.211$ \\
sibling ReLU corr.\ (LCA 12)  & $\mathbf{+0.338}$ & $+0.247$ \\
centered CLIP lift (leaf)     & $\mathbf{+0.724}$ & $+0.623$ \\
\bottomrule
\end{tabular}
\caption{ViT-B/16 decisive-control arms (single seed): HaarSAE vs.\ the
post-hoc-clustered flat SAE, the strongest control. FVU is at parity;
HaarSAE holds a paired centered CLIP-lift advantage of $+0.101$ at the leaf.
The $\lambda{\equiv}0$ and destroy-tree nulls collapse to $\approx\!0$ on the
structural metrics (sibling $+0.000$, CLIP lift $+0.001$).}
\label{tab:vitb-control}
\end{table}

The pattern of the ViT-S control reappears (Tab.~\ref{tab:vitb-control}):
reconstruction is at parity, and HaarSAE keeps a semantic-lift advantage over
the strongest reordering control that the clustering does not optimise
($+0.724$ vs.\ $+0.623$ centered CLIP lift, paired $\Delta{=}{+}0.101$; the
same $+0.101$ quoted in Sec.~\ref{sec:ablations}). Ablating the dominant subtree
is more damaging than random ablation at every level (drop-subtree/drop-random selectivity
$5.79\times$ at $h{=}4$, $9.11\times$ at $h{=}6$, $11.68\times$ at $h{=}8$,
$12.30\times$ at $h{=}10$; reconstruction accuracy $0.799$). As on ViT-S,
though, this ablation selectivity is \emph{not} HaarSAE-specific: the clustered
flat SAE matches it and overtakes at the finest level ($13.19\times$ vs.\
$12.30\times$ at $h{=}10$). The second backbone thus reproduces the paper's
split: the semantic alignment transfers, while ablation selectivity and
coarse stability remain properties of any coherent co-active cluster.

\section{Generalisation across six backbones}
\label{app:backbones}

To show that the negligible reconstruction cost is not specific to supervised
ViT-S, we train the flat SAE ($\lambda{\equiv}0$), HaarSAE, and a matched
Matryoshka SAE \citep{bussmann2024matryoshka,msae_clip_2025} at equal
dictionary size ($\nleaf{=}8192$, $k{=}32$) on six frozen backbones, under a
single FVU convention.

\begin{table}[t]
\centering
\small
\begin{tabular}{lccc}
\toprule
Backbone & flat SAE ($\lambda{=}0$) & HaarSAE & Matryoshka \\
\midrule
ViT-S/16 (sup.) & $\mathbf{0.191}$ & $0.192$ & $0.222$ \\
CLIP ViT-B/16   & $\mathbf{0.066}$ & $0.067$ & $0.147$ \\
CLIP ViT-L/14   & $\mathbf{0.081}$ & $0.083$ & $0.179$ \\
ConvNeXt-S      & $0.146$ & $0.148$ & $\mathbf{0.144}$ \\
ConvNeXt-B      & $0.151$ & $0.153$ & $\mathbf{0.143}$ \\
ConvNeXt-L      & $0.175$ & $0.176$ & $\mathbf{0.164}$ \\
\bottomrule
\end{tabular}
\caption{FVU at $k{=}32$ (per-sample convention; lower is better) for a flat
SAE ($\lambda{=}0$), HaarSAE, and a matched Matryoshka SAE across six
backbones at equal dictionary size ($\nleaf{=}8192$). Matryoshka uses the
reverse-weighting (RW) variant on every backbone. Bold marks the lowest
FVU per backbone.}
\label{tab:backbones}
\end{table}

\begin{table}[t]
\centering
\small
\begin{tabular}{lccc}
\toprule
Backbone & flat SAE ($\lambda{=}0$) & HaarSAE & Matryoshka \\
\midrule
ViT-S/16 (sup.) & $-0.008$ & $\mathbf{+0.623}$ & $-0.004$ \\
CLIP ViT-B/16   & $+0.003$ & $\mathbf{+0.386}$ & $+0.003$ \\
CLIP ViT-L/14   & $+0.002$ & $\mathbf{+0.580}$ & $+0.002$ \\
ConvNeXt-S      & $-0.001$ & $\mathbf{+0.746}$ & $+0.001$ \\
ConvNeXt-B      & $-0.007$ & $\mathbf{+0.761}$ & $+0.002$ \\
ConvNeXt-L      & $-0.001$ & $\mathbf{+0.774}$ & $-0.003$ \\
\bottomrule
\end{tabular}
\caption{Mean-centered CLIP-semantic lift at the leaf ($s{=}0$, height above
the leaf) for a flat
SAE, HaarSAE, and the Matryoshka baseline across six backbones. HaarSAE is
strongly positive on every backbone (bold) while the flat SAE sits at
chance. The Matryoshka SAE, scored on the same binary-tree axis, also sits at
the flat-SAE chance level ($-0.004$ to $+0.003$).}
\label{tab:backbone-clip}
\end{table}

Two patterns hold on every backbone (Tabs.~\ref{tab:backbones},
\ref{tab:backbone-clip}). First, HaarSAE's FVU is within $0.002$ of the flat SAE's, so the tree costs
little reconstruction relative to a plain top-$k$ SAE, not just relative to
our own baseline. Second, the flat SAE carries essentially zero
tree structure everywhere (CLIP lift $\approx\!0$, and near-zero sibling
correlation), whereas HaarSAE is strongly positive, from $+0.386$ on CLIP
ViT-B/16 up to $+0.774$ on ConvNeXt-L - so the structure is manufactured by
the training signal, not inherited from the SAE. Against Matryoshka, HaarSAE
reconstructs $\approx\!2\times$ better on the contrastive CLIP encoders
(where Matryoshka's nested-prefix objective struggles), while Matryoshka is
slightly better on the ConvNeXt backbones (by $0.004$--$0.012$). HaarSAE also
carries binary-tree structure that prefix-nesting does not provide.

Matryoshka's prefix-nesting induces no dyadic sibling relation on the binary
tree (its groups are nested reconstructing prefixes, not sibling pairs), so the
sibling/CLIP-lift metric of Sec.~\ref{ssec:corr}-Sec.~\ref{ssec:semantic-eval} probes
structure Matryoshka does not target. Scoring the trained Matryoshka SAE
directly on the binary-tree axis confirms this quantitatively: the leaf
centered CLIP lift is at the flat-SAE chance level on all six backbones
($-0.004$ to $+0.003$; for ViT-S/16 and the three ConvNeXt backbones, loads
were checked against the reconstruction cosine in Matryoshka's training
logs). To compare the two \emph{structures} on an axis both actually
populate, we then score both on the property they \emph{do} share:
usable coarse granularity. At a matched feature budget of $2^{h}$ we read
HaarSAE off its level-$h$ subtree sums and Matryoshka off its first $2^{h}$
prefix atoms, and probe each for ImageNet class
(Tab.~\ref{tab:matr-granularity}). HaarSAE's coarse levels are far more
class-informative than Matryoshka's matched-size prefixes ($0.171$ vs.\
$0.007$ at $16$ features, $0.608$ vs.\ $0.043$ at $64$, $0.732$ vs.\ $0.306$ at
$256$), the two converging only near the leaves where both approach the full
dictionary. Most of this gap is not specific to the tree: the Matryoshka prefix uses
only its first $2^{h}$ atoms, whereas subtree sums pool all $8192$, and
even a random grouping of the HaarSAE atoms probes far above the prefixes
($0.546$ vs.\ $0.043$ at $64$ features). What the tree adds is the gap
between HaarSAE and random grouping, which appears at $16$ and $64$
features and is gone by $256$.

\begin{center}
\small
\captionof{table}{Linear-probe ImageNet accuracy on ViT-S/16 at a matched
feature budget of $2^{h}$: HaarSAE and the clustered flat SAE read off
their level-$h$ subtree sums, Matryoshka off its first $2^{h}$ prefix
atoms, and ``random'' is a random grouping of the HaarSAE atoms into
$2^{h}$ equal groups (raw \texttt{[CLS]}, $384$ features: $0.780$). The
random column is a five-seed mean and the other columns are single runs,
so compare small differences with the paired results in
Sec.~\ref{ssec:downstream}. The clustered flat SAE probes below random
grouping from $64$ to $1024$ features, so it is a weak baseline there. At
$8192$ features there is nothing to group. Bold marks the best accuracy at
each feature budget, up to differences of $0.001$.}
\label{tab:matr-granularity}
\setlength{\tabcolsep}{4pt}
\begin{tabular}{rrcccc}
\toprule
$h$ & feats $2^{h}$ & HaarSAE & random & Matryoshka & flat-clust. \\
\midrule
$4$  & $\phantom{0}16$ & $\mathbf{0.171}$ & $0.091$ & $0.007$ & $0.113$ \\
$6$  & $\phantom{0}64$ & $\mathbf{0.608}$ & $0.546$ & $0.043$ & $0.399$ \\
$8$  & $256$           & $\mathbf{0.732}$ & $\mathbf{0.733}$ & $0.306$ & $0.675$ \\
$10$ & $1024$          & $0.774$ & $\mathbf{0.780}$ & $0.693$ & $0.765$ \\
$12$ & $4096$          & $\mathbf{0.794}$ & --- & $0.785$ & $\mathbf{0.794}$ \\
$13$ & $8192$          & $\mathbf{0.800}$ & $\mathbf{0.800}$ & $0.789$ & $\mathbf{0.800}$ \\
\bottomrule
\end{tabular}
\end{center}

Interestingly, the retained structure is
\emph{strongest} on the ConvNeXt backbones, suggesting the Haar proximity
finds even more to organise in convolutional feature spaces than in
attention ones.

\section{A concept pyramid at every internal node}
\label{app:pyramid}

The zero-parameter readout of the main paper gives a profile not only at
each leaf but at every internal node, by collapsing a subtree to a single
virtual encoder direction. Read off the top-$1$ activating image (and a
content-grounded class tag) at every node, and the tree becomes a
\emph{concept pyramid}: broad concepts near the root, fine ones at the
leaves.

\begin{figure}[!htb]
\centering
\includegraphics[width=0.66\linewidth]{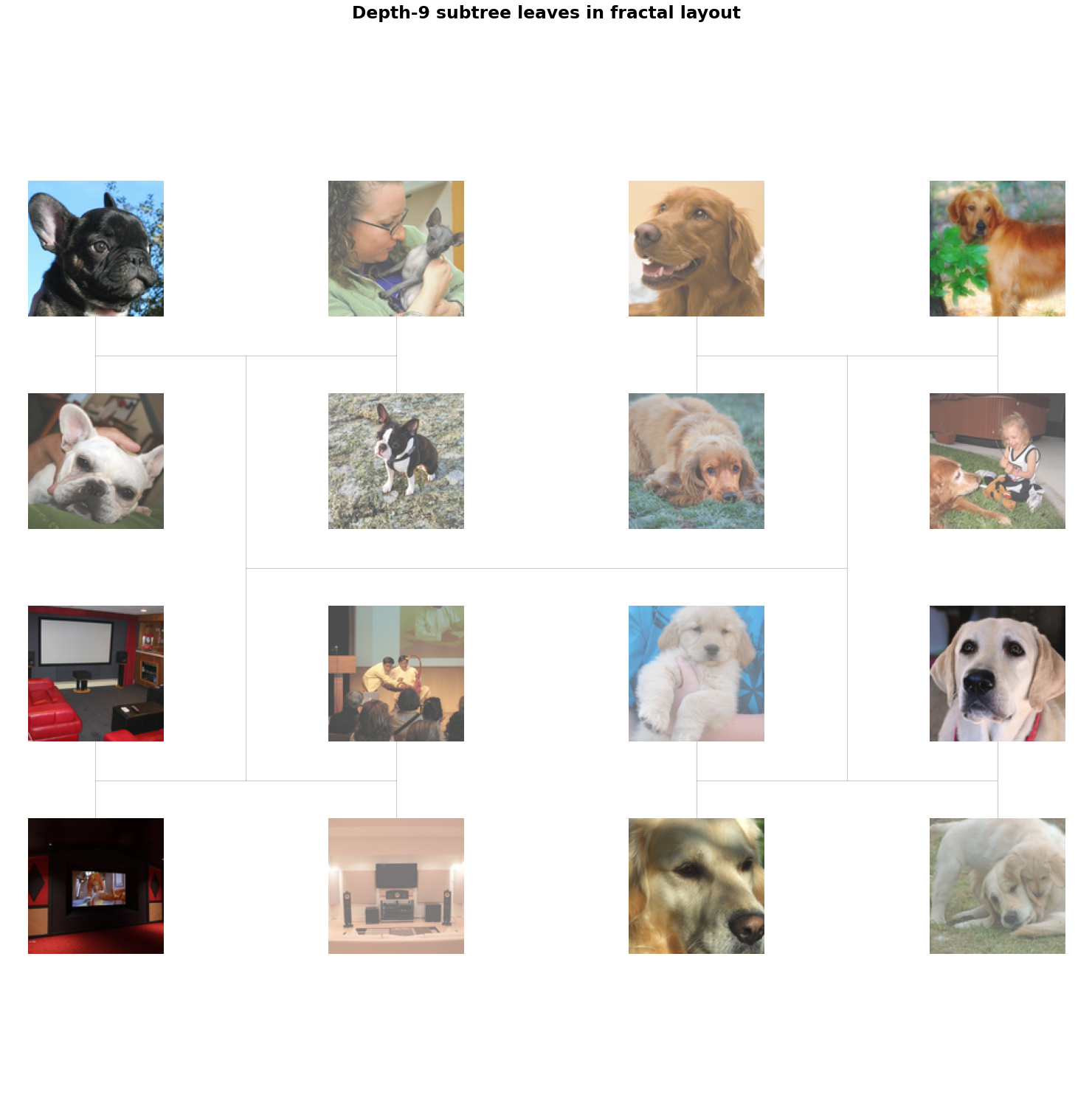}
\caption{\small \textbf{Top-$1$ activating ImageNet image per leaf,
placed at the fractal H-tree layout of the dog-cluster
neighbourhood.} The $16$ leaves of the depth-$9$ subtree
containing the golden-retriever cluster
(leaves $\{2000,\dots,2015\}$) sit at their geometric H-tree
positions; each thumbnail is the single most-activating val image
for that leaf. The right half is a near-pure dog cluster
(retrievers, bulldogs, setters), the left half captures
co-occurring home-theater / room scenes - a coherent secondary
concept the tree groups separately. Tree distance correlates with
semantic distance.}
\label{fig:pyramid-fractal}
\end{figure}

Fig.~\ref{fig:pyramid-fractal} shows the leaf-level version for the
depth-$9$ dog-cluster subtree: neighbouring leaves carry near-duplicate
images, and the two halves of the subtree cleanly separate dogs from the
home-theater scenes they co-occur with. The construction below extends this
to every internal node.

\paragraph{Internal-node prototypes by frequency-weighted Haar
averaging.}
For each internal node $v$ at level $h$ with children $\ell,r$ we
compose the per-node encoder row $\bar W_v$ and bias $\bar b_v$ as
a frequency-weighted average of the children's prototypes,
\[
  \bar W_v = \frac{f_\ell\,\bar W_\ell + f_r\,\bar W_r}{f_\ell+f_r},
  \qquad
  \bar b_v = \frac{f_\ell\,\bar b_\ell + f_r\,\bar b_r}{f_\ell+f_r},
\]
where $f_j$ is the empirical fraction of val images in which leaf
$j$ (or any leaf in its subtree) appears in the hard top-$32$
active set. At leaves the prototype is the model's own encoder
row. The bottom-up recursion gives $\bar W_v$ at all
$2^{d+1}-1=16{,}383$ nodes; reading off the top-$1$ activating val
image then proceeds as at the leaves.

\paragraph{Class tag at each node.}
We additionally train a $1000$-way linear probe on the raw ViT
\texttt{[CLS]} embedding (the head used in
Sec.~\ref{ssec:downstream}). For each val image $i$ we record the
predicted class $c_i$ and the top-$32$ active leaves
$\mathcal T_i$. Per leaf $j$ we count
$L_{j,c}=\sum_i\,\mathbf 1[j\in\mathcal T_i\wedge c_i=c]$, and per
internal node $v$ we sum subtree leaf-votes
$N_{v,c}=\sum_{j\in\text{subtree}(v)} L_{j,c}$. The concept tag for
$v$ is $\arg\max_c N_{v,c}/\sum_{c'} N_{v,c'}$: a content-grounded
label, not a hand-picked one - the ImageNet class the leaves below
$v$ most often classify their top-$32$-triggering images as.

\begin{figure*}[!htb]
\centering
\includegraphics[width=0.86\textwidth]{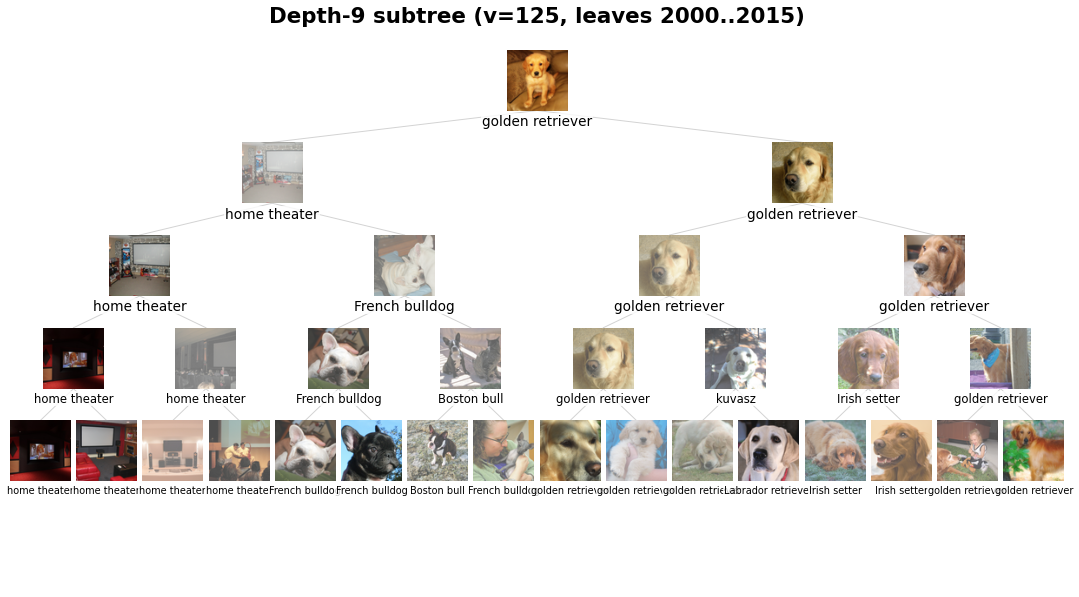}
\caption{\textbf{Top-down view of the same depth-$9$ subtree as
Fig.~\ref{fig:pyramid-fractal}, with per-node class tag.} Each
row is one level of the binary tree, from the depth-$9$ subtree
root at the top to the $16$ leaves at the bottom. The top-$1$
activating val image and the highest-mass concept tag are shown
for every node, internal and leaf. The subtree root is labelled
``golden retriever''; the depth-$10$ children are
``home theater''~/~``golden retriever'', cleanly separating the
co-occurring interior-scene content from the dog content; deeper
splits resolve into ``golden retriever / kuvasz / Irish setter''
on one side and dog-with-furniture compositions on the other.
The tree therefore exposes a coherent hierarchy of concepts
\emph{at every level}, not just at the leaves.}
\label{fig:pyramid-subtree}
\end{figure*}

Fig.~\ref{fig:pyramid-subtree} reads the pyramid top-down within the
hand-picked depth-$9$ dog subtree: the root tag is ``golden retriever'' and
successive splits peel off the co-occurring interior scenes from the dog
content. The same top-down reading applied at the global root (rather than the
hand-picked subtree) gives the identical picture: the first split separates the
val set's two dominant modes, the depth-$2$ split begins to divide animals from
objects, and by depth $5$ the nodes already carry single-class tags, so the
per-node concept summary is a property of the whole tree, not of the subtree we
chose to magnify. The model emits a coherent concept summary at \emph{every}
internal node, which is exactly what makes the multi-scale address usable: an
analyst can name a region at whatever granularity the task needs.

\section{The H-tree layout and colour map}
\label{app:htree}

Every H-tree figure in this supplement uses the same deterministic layout
and colouring, described here for completeness. The H-tree embeds a complete
binary tree of depth $d$ into the plane $\R^{2}$ so that sibling leaves sit
at minimum Euclidean distance while distant subtrees occupy disjoint
quadrants - the property that lets the eye read subtree membership directly.

\paragraph{Construction.}
Let $p^{(h)}_{v}\in\R^{2}$ denote the position of node $v$ at depth
$h$ (root at $h=0$, leaves at $h=d$). The root is placed at the
origin, $p^{(0)}_{0}=(0,0)$. For every internal node at depth $h$, its
two children at depth $h+1$ are placed symmetrically around the parent
at displacement $\ell_{h+1}$ (with $\ell_{m} = 2^{-(m-1)/2}$),
oriented \emph{perpendicular} to the segment that placed the parent -
horizontal when $h+1$ is odd, vertical when even:
\[
  p^{(h+1)}_{2v}, \;p^{(h+1)}_{2v+1}
  \;=\;
  p^{(h)}_{v} \pm \ell_{h+1}\,\hat n_{h+1},
\]
with $\hat n_{h+1}$ the horizontal unit vector when $h+1$ is odd
and vertical when even. The decay $\ell_{h}=2^{-(h-1)/2}$ keeps the
cumulative span bounded so the leaves uniformly tile a square, which is
then rescaled to $[-1,1]^{2}$.

\paragraph{Tree-path colour map.}
We colour each leaf directly from its binary index
$i\in\{0,\dots,2^{d}-1\}$, without using its planar position. For bit
$b\in\{0,\dots,d-1\}$ (most-significant first) let
$\mathrm{bit}_{b}(i)\in\{0,1\}$, and set
\[
\begin{aligned}
  \mathrm{rgb}(i)
  &= \mathrm{clip}_{[0,1]}\Bigl(
     (\tfrac12,\tfrac12,\tfrac12) \\
  &\quad {}+ \sum_{b=0}^{d-1}
     0.5\cdot 0.6^{b}\,(2\,\mathrm{bit}_{b}(i)-1)\,\hat e_{b\bmod 3}
     \Bigr),
\end{aligned}
\]
where $\hat e_{0}, \hat e_{1}, \hat e_{2}$ are the RGB basis vectors. The
geometric weight $0.5\cdot 0.6^{b}$ makes the most-significant bits (early
in the root-to-leaf path) dominate the broad colour, while the
least-significant bits (siblings) contribute only a small wobble. Two
siblings therefore receive \emph{nearly identical} colours; two leaves whose
common ancestor is the root receive \emph{maximally distinct} colours. The
combination gives a single, deterministic, no-training reading of where each
atom sits in the hierarchy of Sec.~\ref{ssec:haar}.

\FloatBarrier
\section{Additional experiments}
\label{app:review}

This section collects additional experiments and clarifications. Unless noted, results are for ViT-S/16 over five seeds, given as mean\,$\pm$
$95\%$ $t$-interval; a difference is \emph{significant} when the interval of
the per-seed paired difference excludes zero. Besides HaarSAE on its own tree
(\emph{haar-fixed}), we use the flat SAE clustered after training
(\emph{flat-clustered}, Sec.~\ref{app:control}) and HaarSAE clustered in
exactly the same way (\emph{haar-clustered}). Comparing the last two isolates
the effect of training, because both dictionaries get the same clustering.
The clustering is fit on the evaluation images, which favours the clustered
models. The \emph{dense} code is the pre-top-$k$ response $t$ that the main
paper uses for CLIP lift and probes; the \emph{sparse} code is the top-$32$
code $z$ that the decoder actually uses.

\subsection{Tree notation}
\label{app:notation}

\begin{figure}[t]
\centering
\begin{tikzpicture}[x=0.62cm,y=0.62cm,every node/.style={font=\footnotesize}]
\fill[blue!8] (-0.35,-0.35) rectangle (3.35,2.3);
\draw[orange,thick,rounded corners] (-0.3,-0.3) rectangle (1.3,0.3);
\foreach \i in {0,...,3} {\draw (2*\i+0.5,1)--(2*\i,0); \draw (2*\i+0.5,1)--(2*\i+1,0);}
\foreach \i in {0,1} {\draw (4*\i+1.5,2)--(4*\i+0.5,1); \draw (4*\i+1.5,2)--(4*\i+2.5,1);}
\draw (3.5,3)--(1.5,2); \draw (3.5,3)--(5.5,2);
\foreach \i in {0,...,7} \fill (\i,0) circle (2pt);
\foreach \i in {0,...,3} \fill (2*\i+0.5,1) circle (2pt);
\foreach \i in {0,1} \fill (4*\i+1.5,2) circle (2pt);
\fill (3.5,3) circle (2pt);
\foreach \h/\y in {0/3,1/2,2/1} \node[anchor=east] at (-0.6,\y) {$h{=}\h$};
\node[anchor=east] at (-0.6,0) {$h{=}d$};
\foreach \s/\y in {0/0,1/1,2/2} \node[anchor=west] at (7.6,\y) {$s{=}\s$};
\node[anchor=west] at (7.6,3) {$s{=}d$};
\node[anchor=north,orange] at (0.5,-0.3) {siblings};
\node[anchor=north,blue!70!black] at (2.5,-0.3) {$2^{s}$ leaves};
\end{tikzpicture}
\caption{Tree notation, drawn for depth $d{=}3$ (the paper uses $d{=}13$,
$\nleaf{=}2^{13}$ atoms). Level $h$ counts from the root ($h{=}0$) down to
the leaves ($h{=}d$); height $s{=}d{-}h$ counts up from the leaves. A node at
height $s$ pools the $2^{s}$ leaves below it (shaded: $s{=}2$). Results at
height $s$ compare sibling nodes of that height, so $s{=}0$ compares sibling
atoms (orange).}
\label{fig:notation}
\end{figure}
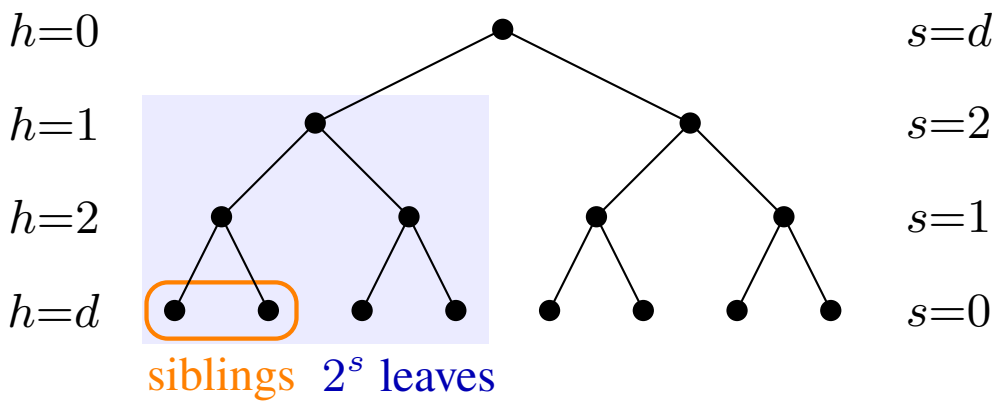

The paper uses two ways of counting tree levels (Fig.~\ref{fig:notation}).
Level $h$ counts from the root and is used for subtree probes, ablation and
stability, where $h$ fixes how many subtrees there are ($2^{h}$). Height $s$
counts from the leaves and is used for sibling correlation and semantic lift,
where $s$ fixes how many atoms each compared node pools ($2^{s}$). Going up
the tree only pools more atoms; a parent is not meant to stand for a more
general concept than its children. This is the sense of \emph{semantic
locality} in the main paper.

\subsection{Identical clustering and the sparse code}
\label{app:identical}

\begin{table}[t]
\centering
\small
\begin{tabular}{lcc}
\toprule
model & dense $t$ & sparse $z$ \\
\midrule
haar-fixed     & $0.621\pm0.014$ & $0.730\pm0.006$ \\
flat-clustered & $0.524\pm0.004$ & $0.517\pm0.004$ \\
haar-clustered & $0.607\pm0.012$ & $0.694\pm0.006$ \\
\bottomrule
\end{tabular}
\caption{Centered CLIP lift between sibling atoms ($s{=}0$), ViT-S/16, five
seeds. FVU is $0.210$, $0.208$ and $0.210$. The sparse lift leaves out atoms
that are never selected, so the two columns do not cover the same atoms for
HaarSAE.}
\label{tab:identical-arms}
\end{table}

\begin{table}[t]
\centering
\small
\setlength{\tabcolsep}{4pt}
\begin{tabular}{lcccc}
\toprule
 & $s{=}0$ & $s{=}1$ & $s{=}2$ & $s{=}3$ \\
\midrule
ViT-S, dense  & $+0.083\pm0.013$ & $+0.077$ & $+0.070$ & $+0.037$ \\
ViT-S, sparse & $+0.178\pm0.007$ & $+0.155$ & $+0.134$ & $+0.084$ \\
ViT-B, dense  & $+0.058\pm0.029$ & $+0.044$ & n.s. & n.s. \\
ViT-B, sparse & $+0.102\pm0.013$ & $+0.087$ & $+0.074$ & $+0.024$ \\
\bottomrule
\end{tabular}
\caption{Identical clustering: centered CLIP lift of haar-clustered minus
flat-clustered, by height $s$ (ViT-S/16 five seeds, ViT-B/16 three seeds).
All values shown are significant; n.s.\ marks a difference that is not.
On ViT-S the raw (uncentered) lift is also higher at every level, in both
codes.}
\label{tab:identical-diff}
\end{table}

Can the flat SAE match HaarSAE simply by being clustered after training? To
answer this, we cluster both trained dictionaries in the same way, so the only
remaining difference is how they were trained. HaarSAE's neighbourhoods are
still more meaningful (Tabs.~\ref{tab:identical-arms} and
\ref{tab:identical-diff}): its centered CLIP lift between siblings is $0.607$
against $0.524$, and it is ahead at every level in both codes. On ViT-B/16
(three seeds; FVU $0.215$ vs.\ $0.211$) the gain holds at every level in the
sparse code, but only for $s{\le}1$ in the dense code.

\emph{Never-selected atoms.} On the validation set, $1{,}129\pm102$ of
HaarSAE's $8192$ atoms ($13.8\%$) never enter the top-$32$, against none for
the flat SAE. These atoms have no sparse code at all, so the sparse lift
skips them. For this reason we do not claim that the lift is stronger in the
sparse code than in the dense one.

\emph{Sparse probes.} Linear probes on subtree sums of the sparse code keep
the ordering of the main paper (Tab.~\ref{tab:sparse-probe}). With $64$
features ($h{=}6$), HaarSAE's own tree reaches $0.612$, against $0.395$ for
flat-clustered.

\begin{table}[t]
\centering
\small
\begin{tabular}{lccccc}
\toprule
$h$ & $4$ & $6$ & $8$ & $10$ & $13$ \\
\midrule
haar-fixed     & $0.220$ & $0.612$ & $0.726$ & $0.753$ & $0.776$ \\
flat-clustered & $0.128$ & $0.395$ & $0.639$ & $0.734$ & $0.768$ \\
haar-clustered & $0.145$ & $0.417$ & $0.649$ & $0.737$ & $0.776$ \\
\bottomrule
\end{tabular}
\caption{ImageNet accuracy of linear probes on the sparse code $z$, summed
within each level-$h$ subtree, i.e.\ $2^{h}$ features (ViT-S/16, five seeds).}
\label{tab:sparse-probe}
\end{table}

\emph{Other metrics.} With identical clustering, HaarSAE also has higher
same-class stability at every level (Tab.~\ref{tab:control-arms}). Ablation
selectivity depends on the random control. With the shared control of
Tab.~\ref{tab:control-arms}, HaarSAE is never behind. With random atoms drawn
from the rest of the top-$32$, the paired differences are $-0.45\pm0.26$,
$+0.43\pm1.02$, $+2.2\pm1.8$ and $+4.2\pm2.6$ at $h{=}4$, $6$, $8$ and $10$:
ahead at $h{=}8,10$, level at $h{=}6$, behind at $h{=}4$. On ViT-B/16,
identical clustering gives higher sibling correlation ($+0.057\pm0.009$),
centered lift ($+0.058\pm0.029$) and stability at $h{=}4$--$13$; the ablation
ratio is higher at $h{=}8$ ($+6.9$) and $h{=}10$ ($+13.3$) with the
rest-of-top-$32$ control and within noise with the shared one.

\emph{The fixed tree is not the best grouping.} Clustering HaarSAE's own atoms
after training (haar-clustered) beats its fixed tree on mid-level stability
and on ablation selectivity ($12.81$ vs.\ $8.08$ at $h{=}10$,
Tab.~\ref{tab:control-arms}). Results reported per level therefore depend on
which tree is used.

\emph{Matryoshka.} Scored in its native prefix order, Matryoshka has no
binary-tree structure, so its lift is at chance level. Clustered in the same
way, an in-repository Matryoshka SAE (one run, FVU $0.226$) reaches a lift of
$0.482$ (dense) and $0.474$ (sparse), below flat-clustered ($0.524$) and
haar-clustered ($0.607$).

\subsection{WordNet lift}
\label{app:wordnet}

The CLIP lift relies on a text model and on mean-centering. The WordNet lift
needs neither: it only uses the WordNet hierarchy, which records which
ImageNet classes are kinds of which. It is computed like the CLIP lift
(Sec.~\ref{ssec:semantic-eval}). Each node $a$ is described by the $20$
classes it responds to most, weighted by its mean post-ReLU activation on each
class, with the weights summing to one; call this vector $w_a$. Two nodes are
scored by $w_a^{\top} S\, w_b$, where $S_{cc'}$ is the Wu-Palmer similarity of
classes $c$ and $c'$: it is high when their closest shared WordNet ancestor
lies deep, close to the classes themselves. The lift is the average score of
sibling pairs minus that of random pairs at the same level; nodes that never
activate are left out.

\begin{table}[t]
\centering
\small
\setlength{\tabcolsep}{4pt}
\begin{tabular}{lcccc}
\toprule
 & $s{=}0$ & $s{=}1$ & $s{=}2$ & $s{=}3$ \\
\midrule
haar-fixed     & $0.221$ & $0.143$ & $0.024$ & $0.004$ \\
flat-clustered & $0.155$ & $0.161$ & $0.159$ & $0.165$ \\
haar-clustered & $0.221$ & $0.225$ & $0.214$ & $0.203$ \\
\midrule
$\Delta_{\text{own}}$          & $+0.066\pm0.002$ & $-0.018$ & $-0.134$ & $-0.161$ \\
$\Delta_{\text{same}}$         & $+0.066$ & $+0.064$ & $+0.055$ & $+0.039$ \\
$\Delta_{\text{same}}$, dense  & $+0.030$ & $+0.031$ & $+0.029$ & $+0.017$ \\
\bottomrule
\end{tabular}
\caption{WordNet (Wu-Palmer) lift on ViT-S/16, five seeds, by height $s$.
$\Delta_{\text{own}}$: haar-fixed minus flat-clustered;
$\Delta_{\text{same}}$: haar-clustered minus flat-clustered (identical
clustering). Sparse code unless marked dense. Every difference is
significant.}
\label{tab:wordnet}
\end{table}

The picture matches the CLIP lift (Tab.~\ref{tab:wordnet}). On its own tree,
HaarSAE beats the clustered flat SAE between sibling atoms
($+0.066\pm0.002$), but not from $s{=}1$ upward: the structure is local. When
both dictionaries are clustered in the same way, HaarSAE is ahead at every
level, in both codes.

\subsection{Matched ablation controls}
\label{app:matched}

\begin{table}[t]
\centering
\small
\setlength{\tabcolsep}{4pt}
\begin{tabular}{lcccc}
\toprule
$h$ (atoms) & count & activation & norm & unmatched \\
\midrule
$4$ ($512$)  & $3.49\times$ & $4.60\times$ & $2.70\times$ & $10.0\%$ \\
$6$ ($128$)  & $6.02\times$ & $7.86\times$ & $3.78\times$ & $8.8\%$ \\
$8$ ($32$)   & $7.86\times$ & $9.82\times$ & $4.07\times$ & $9.1\%$ \\
$10$ ($8$)   & $9.97\times$ & $11.93\times$ & $4.44\times$ & $9.3\%$ \\
\bottomrule
\end{tabular}
\caption{Subtree ablation ratio for haar-fixed (ViT-S/16, five seeds): accuracy
drop from removing the dominant subtree's active atoms, divided by the drop
from removing random active atoms outside it, matched on count, on total
activation or on the norm of the removed reconstruction. The last column is
the share of samples that cannot be matched on norm and are left out (at most
$0.7\%$ for activation). This evaluation uses its own seeds and probe, so its
ratios should not be compared with Tabs.~\ref{tab:causal-supp} or
\ref{tab:control-arms}.}
\label{tab:matched}
\end{table}

Does subtree ablation hurt more only because it removes more signal? We
matched the random removal on size rather than on atom count
(Tab.~\ref{tab:matched}). Matching total activation \emph{raises} the ratio:
a subtree's atoms carry less activation than the same number of random atoms.
Matching the size of the removed reconstruction lowers it, so part of the
effect is that a subtree removes more of the reconstruction. Even so, subtree
removal hurts $2.7$--$4.4\times$ more. Co-active atoms in a subtree therefore
jointly carry class evidence; this does not make a subtree a causal concept.
The samples that cannot be matched are the high-impact ones, so the matched
ratios are conservative. Each model leaves out different samples, so we do
not compare matched ratios between models. On ViT-B/16 (three seeds) the
norm-matched ratio is $2.8$, $4.1$, $4.9$ and $6.0\times$ at $h{=}4$--$10$.

\subsection{Persistence without the Haar loss}
\label{app:persistence}

\begin{table}[t]
\centering
\small
\setlength{\tabcolsep}{4pt}
\begin{tabular}{lccccc}
\toprule
extra epochs & $0$ & $100$ & $400$ & $800$ & flat, $800$ \\
\midrule
FVU            & $0.2093$ & $0.2085$ & $0.2083$ & $0.2081$ & $0.2085$ \\
sibling corr.  & $0.261$  & $0.218$  & $0.191$  & $0.180$  & $0.001$ \\
raw CLIP lift  & $0.080$  & $0.072$  & $0.066$  & $0.063$  & $-0.001$ \\
\bottomrule
\end{tabular}
\caption{HaarSAE trained for $800$ more epochs without the Haar loss (fresh
optimiser), and the flat SAE given the same extra training; one run each.
Sibling correlation is post-ReLU; the lift is the uncentered CLIP lift at
$s{=}0$.}
\label{tab:persistence}
\end{table}

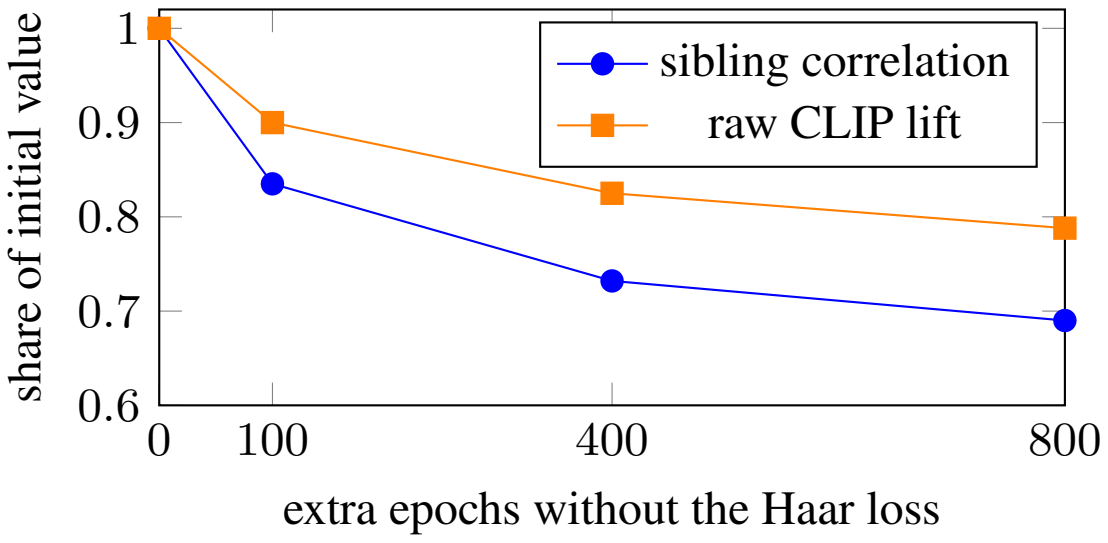
\begin{figure}[t]
\centering
\begin{tikzpicture}
\begin{axis}[width=0.9\columnwidth,height=4.2cm,xlabel={extra epochs without the Haar loss},
  ylabel={share of initial value},ymin=0.6,ymax=1.02,xmin=0,xmax=800,
  xtick={0,100,400,800},legend pos=north east,legend style={font=\footnotesize},
  tick label style={font=\footnotesize},label style={font=\footnotesize}]
\addplot[mark=*,blue] coordinates {(0,1) (100,0.835) (400,0.732) (800,0.690)};
\addlegendentry{sibling correlation}
\addplot[mark=square*,orange] coordinates {(0,1) (100,0.900) (400,0.825) (800,0.788)};
\addlegendentry{raw CLIP lift}
\end{axis}
\end{tikzpicture}
\caption{Decay of the structure in Tab.~\ref{tab:persistence}, relative to
the start of the extra training. The flat SAE stays at about zero on both.}
\label{fig:persistence}
\end{figure}

The final objective is plain reconstruction, so does the tree survive if
training simply continues without the Haar loss? We trained the final HaarSAE
for $800$ more epochs with a fresh optimiser, and gave the flat SAE the same
extra training (Tab.~\ref{tab:persistence}, Fig.~\ref{fig:persistence}).
HaarSAE's FVU catches up with the flat SAE within about $100$ epochs. The
structure fades, quickly at first and then slowly: after $800$ epochs $69\%$
of the sibling correlation and $79\%$ of the lift remain. The raw lift falls
by $0.008$ in the first $100$ epochs and by $0.0004$ in the last $100$. This
does not show that the structure would survive arbitrarily long training,
which we list as a limitation.

\subsection{Weighting of the Haar loss}
\label{app:alpha}

\begin{table}[t]
\centering
\small
\setlength{\tabcolsep}{4pt}
\begin{tabular}{lccc}
\toprule
weighting & $\lambda_{0}$ & FVU & lift at $s{=}0/1/2/3$ \\
\midrule
$\alpha{=}0$ (Eq.~\ref{eq:haar}) & $4$ & $0.2094$ & $0.619/0.396/0.079/0.027$ \\
$\alpha{=}0.5$ & $5.82$ & $0.2099$ & $0.412/0.241/0.073/0.021$ \\
$\alpha{=}1$ & $17.34$ & $0.2163$ & ${\approx}0$ at every level \\
\bottomrule
\end{tabular}
\caption{Level weighting of the Haar loss: each sibling pair at height $s$ is
weighted by $m^{\alpha}$, where $m{=}2^{s}$ is the number of leaves per
compared node. One run each; dense centered CLIP lift. For $\alpha{=}0.5$ and
$1$, $\lambda_{0}$ is chosen so that the initial pull matches
Eq.~\ref{eq:haar}.}
\label{tab:alpha}
\end{table}

Eq.~\ref{eq:haar} weights all sibling comparisons equally, so fine levels,
which have many more pairs, dominate the loss. Why not use the textbook,
orthonormal Haar weights, which balance the levels ($\alpha{=}1$ in
Tab.~\ref{tab:alpha})? By Parseval's identity, the orthonormal Haar energy
summed over all levels equals $\sum_{i}\|\phi^{(d)}_{i}-\bar\phi\|^{2}$, the
total spread of the leaf profiles around their mean $\bar\phi$. That quantity
is the same however the leaves are arranged, so it cannot shape a tree. A run
with these weights indeed learns none (sibling correlation $0.007$, lift
${\approx}0$) and also reconstructs worse. An intermediate weighting
($\alpha{=}0.5$) lowers the lift at every level. Each setting is a single
run.

\subsection{Other datasets, without retraining}
\label{app:transfer}

\emph{ImageNet-Sketch} ($50{,}889$ sketches of the $1000$ ImageNet classes)
tests a change of style with the same classes. FVU is $0.382$ for HaarSAE and
$0.385$ for the flat SAE. HaarSAE's tree was learned on photos, while the flat
SAE is clustered on the sketches themselves. HaarSAE's own tree still has a
higher centered CLIP lift ($+0.025\pm0.009$; raw $+0.010\pm0.004$), with equal
sibling correlation ($0.129$ vs.\ $0.130$). With identical clustering,
HaarSAE is ahead on sibling correlation ($+0.039\pm0.038$), centered lift
($+0.068\pm0.022$), raw lift ($+0.014\pm0.003$), stability at $h{=}5$--$13$
and ablation selectivity at $h{=}6$--$10$.

\emph{Places365} ($365$ scene classes) tests new classes. FVU is $0.298$ for
HaarSAE and $0.296$ for the flat SAE. With identical clustering, HaarSAE's
sparse lift is higher at every level ($+0.046\pm0.009$ at $s{=}0$), and its
dense lift only at $s{=}0$ ($+0.019\pm0.010$). The tree learned on ImageNet
does not fit the new classes: against a flat SAE clustered on Places365, its
dense lift is $0.060$ lower at $s{=}0$. The tree should be rebuilt for new
data.

\subsection{Label propagation}
\label{app:labelprop}

\begin{table}[t]
\centering
\small
\begin{tabular}{lcc}
\toprule
model & Places365 & Sketch \\
\midrule
haar-fixed     & $0.072$ & $0.098$ \\
flat-clustered & $0.070$ & $0.071$ \\
haar-clustered & $0.109$ & $0.136$ \\
HaarSAE, leaves in random order & $0.006$ & $0.001$ \\
flat, clustered on target & $0.096$ & $0.080$ \\
\bottomrule
\end{tabular}
\caption{Label propagation: share of unlabelled atoms that receive their
correct label (five seeds). Trees are built on ImageNet, except in the last
row.}
\label{tab:labelprop}
\end{table}

As a practical test of the tree, we label $25\%$ of the active atoms with the
class they respond to most on the target dataset. Every other active atom
copies the label of its nearest labelled relative in the tree, and is scored
against its own top class (Tab.~\ref{tab:labelprop}). The criterion we set in
advance required HaarSAE's own tree to beat both flat-clustered and the random
order on both datasets; \textbf{it was not met}, because on Places365 the gain
over flat-clustered is not significant ($+0.002\pm0.002$). With identical
clustering, HaarSAE is better by $3.9\pm0.2$ points on Places365 and
$6.5\pm0.5$ points on Sketch; this is a secondary analysis. Accuracy is low
for every method.

\end{document}